\documentclass{article}

\usepackage{arxiv}

\usepackage[utf8]{inputenc} 
\usepackage[T1]{fontenc}    
\usepackage{amsmath,amssymb,amsfonts}
\usepackage{graphicx}
\usepackage[dvipsnames]{xcolor}
\usepackage{booktabs}       
\usepackage{nicefrac}       
\usepackage{microtype}      
\usepackage[numbers,sort&compress]{natbib}
\usepackage{url}            
\usepackage{hyperref}       
\hypersetup{colorlinks=true, linkcolor=blue!60!black, citecolor=blue!60!black, urlcolor=blue!60!black}
\usepackage{doi}

\newcommand{\codeurl}{https://github.com/kestelnadomu/mlo}       
\newcommand{\dataurl}{https://kaggle.com/ds/14291177}

\def\resourcesname{{\bfseries \emph{Resources}}}%
\def\resources#1{\par\addvspace\medskipamount{\rightskip=0pt plus1cm
\def\and{\ifhmode\unskip\nobreak\fi\ $\cdot$
}\noindent\resourcesname\enspace\ignorespaces#1\par}}

\providecommand{\Description}[1]{}

\usepackage{subcaption}
\usepackage{tabularx}
\usepackage{float}
\usepackage{tikz}
\usetikzlibrary{arrows.meta,positioning,backgrounds,shadows}
\tikzset{
  scmnode/.style={circle, draw, thick, minimum size=7mm, inner sep=0pt},
  scmhidden/.style={scmnode, dashed},
  scmout/.style={scmnode, fill=gray!20},
  scmedge/.style={-{Stealth[length=2mm]}, thick},
  scmspurious/.style={scmedge, red!75!black},
  pvar/.style={circle, draw, thick, minimum size=6.5mm, inner sep=0pt, fill=white,},
  pfun/.style={rectangle, rounded corners=2pt, draw, thick, minimum width=10mm, minimum height=8mm, align=center, inner sep=2pt},
  pfrozen/.style={pfun, fill=gray!15, draw=gray!70!black},
  plearned/.style={pfun, fill=blue!10, draw=blue!65!black},
  puser/.style={pfun, fill=orange!20, draw=orange!80!black},
  pedge/.style={-{Stealth[length=1.8mm]}, thick},
  pgiven/.style={pvar, line width=1.6pt},
  popen/.style={pvar, thin},
  punknown/.style={thick, dashed},
}
\newcommand{\prole}{\scriptsize\sffamily}
\tikzset{
  flow/.style={-{Stealth[length=1.8mm]}, thick, shorten <=3pt, shorten >=3pt},
  iconlabel/.style={font=\scriptsize\sffamily, align=center, inner sep=1pt},
  llmcolor/.style={draw=blue!65!black, text=blue!65!black},
  pics/page/.style={code={
    \draw[thick, fill=white, line join=round]
      (-0.35,-0.45) -- (-0.35,0.45) -- (0.15,0.45) -- (0.35,0.25) -- (0.35,-0.45) -- cycle;
    \draw[thick, line join=round] (0.15,0.45) -- (0.15,0.25) -- (0.35,0.25);
  }},
  pics/doc/.style={code={
    \pic {page};
    \foreach \y in {0.12,-0.02,-0.16,-0.30} \draw[gray] (-0.22,\y) -- (0.22,\y);
  }},
  pics/docs/.style={code={
    \pic at (0.16,0.12) {doc};
    \pic at (0.08,0.06) {doc};
    \pic {doc};
  }},
  pics/list/.style={code={
    \pic {page};
    \foreach \y in {0.10,-0.07,-0.24} {
      \fill (-0.21,\y) circle (0.025);
      \draw[gray] (-0.13,\y) -- (0.22,\y);
    }
  }},
  pics/cv/.style={code={
    \pic {page};
    \fill[#1] (-0.20,0.28) circle (0.065);
    \fill[#1] (-0.30,0.10) arc[start angle=180, end angle=0, radius=0.10] -- cycle;
    \draw[line width=1.5pt, gray!70] (-0.04,0.27) -- (0.08,0.27);
    \draw[gray] (-0.04,0.15) -- (0.08,0.15);
    \foreach \y in {-0.04,-0.16,-0.28} \draw[gray] (-0.24,\y) -- (0.24,\y);
  }},
  pics/cv/.default=gray!50,
  pics/table/.style={code={
    \fill[#1] (-0.45,0.25) rectangle (0.45,0.40);
    \foreach \y in {0.10,-0.05,-0.20} \draw[gray] (-0.45,\y) -- (0.45,\y);
    \foreach \x in {-0.15,0.15} \draw[gray] (\x,-0.35) -- (\x,0.40);
    \draw[thick] (-0.45,0.25) -- (0.45,0.25);
    \draw[thick] (-0.45,-0.35) rectangle (0.45,0.40);
  }},
  pics/table/.default=gray!25,
  pics/person/.style={code={
    \draw[thick, fill=#1] (-0.26,-0.40) .. controls (-0.26,0.0) and (0.26,0.0) .. (0.26,-0.40) -- cycle;
    \draw[thick, fill=#1] (0,0.10) circle (0.14);
  }},
  pics/person/.default=white,
  pics/people/.style={code={
    \pic at (0.24,0.08) {person=gray!20};
    \pic {person};
  }},
  pics/dag/.style={code={
    \begin{scope}[every node/.style={circle, draw, thick, minimum size=2.8mm, inner sep=0},
                  mini/.style={-{Stealth[length=1.2mm]}, semithick}]
      \node[fill=white]                (dagO) at (-0.42, 0.36) {};
      \node[fill=gray!20, dash pattern=on 1.2pt off 0.8pt] (dagT) at (-0.42,-0.36) {};
      \node[fill=white]                (dagW) at (0.04, 0)     {};
      \node[fill=white]                (dagY) at (0.50, 0)     {};
      \draw[mini, red!75!black] (dagO) -- (dagW);
      \draw[mini, red!75!black] (dagO) to[bend left=25] (dagY);
      \draw[mini] (dagT) -- (dagW);
      \draw[mini] (dagT) to[bend right=25] (dagY);
      \draw[mini] (dagW) -- (dagY);
    \end{scope}
  }},
  equations/.style={draw, thick, fill=white, rounded corners=2pt, inner sep=3pt, font=\tiny},
  pics/chip/.style={code={
    \foreach \i in {-0.14,0,0.14} {
      \draw[thick, blue!65!black] (\i,0.26) -- (\i,0.36);
      \draw[thick, blue!65!black] (\i,-0.26) -- (\i,-0.36);
      \draw[thick, blue!65!black] (0.26,\i) -- (0.36,\i);
      \draw[thick, blue!65!black] (-0.26,\i) -- (-0.36,\i);
    }
    \draw[thick, llmcolor, fill=blue!10, rounded corners=1pt] (-0.26,-0.26) rectangle (0.26,0.26);
    \node[font=\tiny\sffamily\bfseries, text=blue!65!black] {LLM};
  }},
  pics/embed/.style={code={
    \foreach \y/\t in {0.32/55, 0.16/20, 0/80, -0.16/35, -0.32/65}
      \draw[thick, fill=#1!\t, rounded corners=0.8pt] (-0.15,{\y-0.07}) rectangle (0.15,{\y+0.07});
  }},
  pics/embed/.default=blue,
  pics/target/.style={code={
    \draw[thick, fill=white] (0,0) circle (0.36);
    \draw[thick, fill=#1] (0,0) circle (0.24);
    \draw[thick, fill=white] (0,0) circle (0.12);
    \fill (0,0) circle (0.045);
  }},
  pics/target/.default=gray!25,
}
\newcommand{\pipeicon}[4][]{%
  \begin{scope}[local bounding box=#2, shift={(#4)}]
    \pic[#1] {#3};
  \end{scope}%
}

\usepackage{multicol}
\usepackage{tcolorbox}
\tcbuselibrary{breakable,skins,raster}

\newcommand{\slot}[1]{\textcolor{teal!70!black}{[#1]}}      
\newcommand{\promptvar}[1]{\textcolor{orange!80!black}{\{#1\}}} 
\newcommand{\changed}[1]{\textcolor{red!75!black}{#1}}      
\usepackage{soulutf8}
\makeatletter
\newcommand{\highlighted}[3]{{
  \def\SOUL@ulleaders{\leaders\hbox{%
    \rlap{\textcolor{#2}{\vrule\@height 2ex\@depth .6ex\@width .25pt}}%
    \textcolor{#1}{\vrule\@height -.3ex\@depth .45ex\@width .25pt}}}%
  \textcolor{#1}{\hl{#3}}}}
\makeatother
\newcommand{\factright}[1]{\highlighted{green!50!black}{green!12}{#1}} 
\newcommand{\factwrong}[1]{\highlighted{red!75!black}{red!12}{#1}}     

\newcommand{\boxicon}[1]{\tikz[baseline=-0.75ex, scale=0.36, transform shape]\pic{#1};\ }

\tcbset{simbox/.style={enhanced, breakable, colback=white, colframe=gray!55!black,
    colbacktitle=gray!12, coltitle=black, boxrule=0.5pt, arc=2pt,
    left=4pt, right=4pt, top=3pt, bottom=3pt, toptitle=1pt, bottomtitle=1pt,
    fonttitle=\small\sffamily\bfseries, fontupper=\footnotesize,
    before upper={\setlength{\parskip}{3pt}\setlength{\parindent}{0pt}}},
  figbox/.style={simbox, unbreakable, before skip=0pt, after skip=0pt},
  llmtitle/.style={colbacktitle=blue!10, coltitle=blue!65!black},
  scmbox/.style={colframe=red!65!black, colbacktitle=red!10, coltitle=red!65!black}}

\tcbset{titledbox/.style={enhanced, breakable,
    colback=white, colframe=green!60!black, boxrule=1.2pt, arc=4mm,
    left=6pt, right=6pt, top=8pt, bottom=6pt,
    fonttitle=\sffamily\bfseries, coltitle=green!50!black,
    attach boxed title to top left={xshift=5mm, yshift=-\tcboxedtitleheight/2},
    boxed title style={colback=white, colframe=white, boxrule=0pt, sharp corners, left=3pt, right=3pt},
    before skip=12pt, after skip=10pt}}

\newcommand{\boxcaptions}{\captionsetup{skip=4pt}}

\newcommand{\exUnit}{1898}
\newcommand{\exSeed}{3}
\newcommand{\exSeedSubject}{psychology}
\newcommand{\exTemplate}{3}
\newcommand{\exPersona}{97}
\newcommand{\exJobTitle}{Police Officer}
\newcommand{\exTarget}{Western Europe}

\usepackage{ifthen}
\newboolean{include-notes}
\setboolean{include-notes}{true}
\newcommand{\nb}[3]{\ifthenelse{\boolean{include-notes}}{{\colorbox{#2}{\bfseries\sffamily\scriptsize\textcolor{white}{#1}}}{\ \textcolor{#2}{\small\textit{#3}}}}{}}

\definecolor{vividorange}{HTML}{FF8C00}
\definecolor{vividblue}{HTML}{1E90FF}

\newcommand{\Boxed}[1]{\ifthenelse{\boolean{include-notes}}{\colorbox{violet}{\bfseries\sffamily\scriptsize\textcolor{white}{#1}}}{}}

\begin{document}

\title{Debiasing Text Representations with Modular Latent-Space Operations}

\renewcommand{\shorttitle}{Debiasing Text Representations with Modular Latent-Space Operations}
\renewcommand{\headeright}{Preprint}
\renewcommand{\undertitle}{Preprint}
\date{}

\author{
  Leonhard Kestel\textsuperscript{1,2,}\thanks{Shared first authorship.} \\
  \texttt{leo.kestel@lmu.de}
  \And
  Philip Boustani\textsuperscript{1,2,}\footnotemark[1] \\
  \texttt{philip.boustani@lmu.de}
  \AND
  Ludwig Bothmann\textsuperscript{1,2} \\
  \texttt{ludwig.bothmann@stat.uni-muenchen.de}
  \And
  Christoph Kern\textsuperscript{1,2} \\
  \texttt{christoph.kern@stat.uni-muenchen.de}
  \AND
  \normalfont\textsuperscript{1}Ludwig-Maximilians-Universität München, Germany \quad
  \textsuperscript{2}Munich Center for Machine Learning, Germany
}

\maketitle
\setcounter{footnote}{0} 

\begin{abstract}
Many pre-processing techniques for structured data carry conceptual meaning: they mitigate bias, preserve privacy, or estimate how an observation would look if one of its variables were changed.
For text, images, or audio, such operations are hard to apply, because the relevant concepts are only implicitly present in the input and entangled with each other.
We propose \textit{modular latent-space operations} (MLOs), a pipeline that translates debiasing operations defined on structured data into the latent space of a pre-trained encoder for unstructured data.
The MLO pipeline consists of the \emph{reader} that first infers a structured state from a latent representation, second a user-defined \emph{operator}, which transforms this state, and third the \emph{renderer} that writes the transformed state back into the latent representation.
The conceptual pre-processing thus entirely resides in an explicit operation that can be exchanged without retraining the encoder, the downstream model, or any module of the pipeline.
While MLOs are agnostic to the data modality, we illustrate the pipeline on the task of counterfactual fairness in text-based algorithmic hiring.
We study two renderer families, \emph{minimal edits} and \emph{constant-noise edits}, in a controlled simulation study, which separates the errors of reading, operating, and rendering.
The data is sampled from a known structural causal model and incorporates LLM-generated CVs with ground-truth counterfactuals as a test target.
Our results indicate that several renderer implementations generate realistic counterfactual representations that faithfully reproduce the target state, preserve unobserved features, and lead to fairer predictions.
\end{abstract}

\keywords{Representation Editing \and Text Pre-processing \and Bias Mitigation \and Counterfactual Fairness}

\resources{Code: \url{\codeurl} \and Data: \url{\dataurl}}

\section{Introduction}  \label{sec:intro}

Research in algorithmic fairness and bias mitigation has proposed a wide range of pre-processing techniques to reduce bias in data \cite{caton_fairness_2024}.
Pre-processing techniques transform data according to conceptual notions of fairness, e.g., by aligning the feature or outcome distributions of demographic groups \cite{feldman2015certifying}, mapping individuals to fair prototypes \cite{zemel_learning_2013}, or estimating a counterfactual version of the data \cite{plecko2024fairadapt,bothmann2023causal}.
Adjacent fields, such as privacy in machine learning, use similar conceptual pre-processing methods \cite{liu_privacy_2022}. These methods have in common that they adjust certain features and thus change the joint distribution of the data.
%
However, most of these approaches are designed for tabular data, where concepts correspond to explicit variables that can be read and adjusted directly.
Pre-processing data of other modalities, such as text, images, or audio, is more complex. Here, concepts are only implicitly present in the input, entangled with each other and come with unobserved features such as writing style, which complicates adjusting them in isolation.

Typical models that utilize these types of data first encode them as a latent vector, on which the prediction is then made. Editing latent representations has hence gained growing attention, particularly in natural language processing research \cite{ravfogel2020inlp,belrose2023leace,wu2024reft}.
In this space, existing approaches differ in their objectives, which are customized to the practitioners' requirements: erasure methods, for example, can remove attribute information from a representation \cite{belrose2023leace} but cannot conduct counterfactual editing on their own \cite{lemberger2024counterfactual}. 
Also, many model architectures are incompatible with one another.
As an example, StyleFlow's edits rely on StyleGAN codes and layers \cite{abdal2021styleflow} and cannot be applied to the hidden LLM states from ReFT \cite{wu2024reft}. 
Furthermore, not all practitioners have the computational resources to train a foundation model or large encoder from scratch \cite{strubell2019energy}.
This motivates a common interface that separates bias mitigation from the model architecture, allowing integration with arbitrary encoders.

\begin{figure}
    \centering
    \begin{subfigure}[c]{0.4\linewidth}
        \centering
        \resizebox{.95\linewidth}{!}{\newcommand{\probcard}[5]{%
  \node[#2] (#1) at (#3) {};
  \begin{scope}[shift={([yshift=2.6mm]#1.center)}, scale=0.75, transform shape]
    \pic {#4};
  \end{scope}
  \node[font=\small, inner sep=0pt] at ([yshift=-4.4mm]#1.center) {#5};
}

\begin{tikzpicture}[
    card/.style={rounded corners=4pt, draw=gray!55, line width=0.6pt, fill=white,
        minimum width=1.25cm, minimum height=1.4cm,
        drop shadow={opacity=0.15, shadow xshift=0.5pt, shadow yshift=-0.8pt}},
    given/.style={card, draw=black!85, line width=1.6pt},
    known/.style={-{Latex[round, length=2.2mm, width=1.9mm]}, line width=0.9pt, draw=black!75,
        shorten <=2pt, shorten >=2pt},
    unknown/.style={line width=0.9pt, draw=black!50, dash pattern=on 3pt off 2.5pt,
        shorten <=2pt, shorten >=2pt},
    world/.style={rounded corners=6pt, line width=1.6pt, draw opacity=0.2},
    worldlabel/.style={font=\prole\bfseries, text opacity=0.6},
  ]
  \path[world, fill=red!5, draw=red]             (-0.9, -2.95) rectangle (2.875, 3.4);
  \path[world, fill=teal!7, draw=green!55!black] (2.975, -2.95) rectangle (6.75, 3.4);
  \node[worldlabel, text=red]             at (0.9875, 3.1) {biased world};
  \node[worldlabel, text=green!55!black] at (4.8625, 3.1) {debiased world};

  \probcard{x}{given}{0, 0}{cv=red!50}{$x$}
  \probcard{s}{card}{1.95, 2.1}{table=red!30}{$s$}
  \probcard{z}{card}{1.95, 0}{embed=red}{$z$}
  \probcard{y}{card}{1.95, -2.1}{target=red!30}{$y$}
  \probcard{s2}{card}{3.9, 2.1}{table=green!55!black!30}{$s'$}
  \probcard{z2}{card}{3.9, 0}{embed=green!55!black}{$z'$}
  \probcard{y2}{given}{3.9, -2.1}{target=green!55!black!30}{$y'$}
  \probcard{x2}{given}{5.85, 0}{cv=green!55!black!50}{$x'$}

  \draw[known] (x) -- (z);
  \draw[known] (z2) -- (x2);
  \draw[known] (z) -- (y);
  \draw[known] (s) -- (s2);
  \draw[known] (z2) -- (y2);
  \draw[unknown] (z) -- (s);
  \draw[unknown] (z) -- (z2);
  \draw[unknown] (z2) -- (s2);
\end{tikzpicture}}
        \caption{Problem setting}
        \label{fig:problem}
    \end{subfigure}
    \hfill
    \begin{minipage}[c]{0.58\linewidth}
        \begin{subfigure}{.95\linewidth}
            \centering
            \resizebox{\linewidth}{!}{\begin{tikzpicture}
    \node[pvar]     (x)  at (0, 0)       {$x$};
    \node[pfrozen]  (phi) at (1.2, 0)    {$\varphi$\\[-1pt]\prole encode};
    \node[pvar]     (z)  at (2.4, 0)     {$z$};
    \node[plearned] (psi) at (3.6, 1.05) {$\psi$\\[-1pt]\prole read};
    \node[pvar]     (s)  at (4.8, 1.05)  {$s$};
    \node[puser]    (om) at (6.2, 1.05)  {$\omega_S$\\[-1pt]\prole operate};
    \node[pvar]     (s2) at (7.6, 1.05)  {$s'$};
    \node[plearned] (rho) at (7.6, 0)    {$\rho$\\[-1pt]\prole render};
    \node[pvar]     (z2) at (8.8, 0)    {$z'$};
    \node[pfrozen]  (pi) at (10.0, 0)    {$\pi$\\[-1pt]\prole predict};
    \draw[pedge] (x) -- (phi);
    \draw[pedge] (phi) -- (z);
    \draw[pedge] (z) |- (psi);
    \draw[pedge] (psi) -- (s);
    \draw[pedge] (s) -- (om);
    \draw[pedge] (om) -- (s2);
    \draw[pedge] (s2) -- (rho);
    \draw[pedge] (z) -- (rho);
    \draw[pedge] (rho) -- (z2);
    \draw[pedge] (z2) -- (pi);
    \begin{scope}[on background layer]
        \draw[dashed, thick, black!50, rounded corners=4pt, fill=yellow!10] (2.95, -0.65) rectangle (8.25, 1.55);

    \end{scope}
    \node[align=center, anchor=south, inner sep=2pt] at (3.6, -0.6) {$\omega_Z$: \prole MLO};
\end{tikzpicture}}
            \caption{MLO: minimal latent editing}
            \label{fig:mlo-edit}
        \end{subfigure}

        \medskip
        \begin{subfigure}{.95\linewidth}
            \centering
            \resizebox{\linewidth}{!}{\begin{tikzpicture}
    \node[pvar]     (x)  at (0, 0)       {$x$};
    \node[pfrozen]  (phi) at (1.2, 0)    {$\varphi$\\[-1pt]\prole encode};
    \node[pvar]     (z)  at (2.4, 0)     {$z$};
    \node[plearned] (psi) at (3.6, 1.05) {$\psi$\\[-1pt]\prole read};
    \node[pvar]     (s)  at (4.8, 1.05)  {$s$};
    \node[plearned] (abd) at (4.8, -1.05) {$\rho^{-1}$\\[-1pt]\prole abduct};
    \node[pvar]     (u)  at (6.2, -1.05) {$u$};
    \node[puser]    (om) at (6.2, 1.05)  {$\omega_S$\\[-1pt]\prole operate};
    \node[pvar]     (s2) at (7.6, 1.05)  {$s'$};
    \node[plearned] (rho) at (7.6, 0)    {$\rho$\\[-1pt]\prole render};
    \node[pvar]     (z2) at (8.8, 0)    {$z'$};
    \node[pfrozen]  (pi) at (10.0, 0)    {$\pi$\\[-1pt]\prole predict};
    \draw[pedge] (x) -- (phi);
    \draw[pedge] (phi) -- (z);
    \draw[pedge] (z) |- (psi);
    \draw[pedge] (z) |- (abd);
    \draw[pedge] (psi) -- (s);
    \draw[pedge] (s) -- (abd);
    \draw[pedge] (s) -- (om);
    \draw[pedge] (om) -- (s2);
    \draw[pedge] (abd) -- (u);
    \draw[pedge] (s2) -- (rho);
    \draw[pedge] (u) -| (rho);
    \draw[pedge] (rho) -- (z2);
    \draw[pedge] (z2) -- (pi);
    \begin{scope}[on background layer]
        \draw[dashed, thick, black!50, rounded corners=4pt, fill=yellow!10] (2.95, -1.6) rectangle (8.25, 1.55);
    \end{scope}
    \node[align=center, anchor=south, inner sep=2pt] at (3.6, -1.55) {$\omega_Z$: \prole MLO};
\end{tikzpicture}}
            \caption{MLO: constant-noise editing}
            \label{fig:mlo-flow}
        \end{subfigure}
    \end{minipage}
    \caption{Problem and MLO pipeline. (\subref{fig:problem}) Problem setting: solid arrows are known mappings, dashed lines are unknown mappings that are learned in MLOs, thick outlines symbolize input and target variables during inference. (\subref{fig:mlo-edit}, \subref{fig:mlo-flow}) MLO pipeline. Grey: frozen; blue: learned once from factual $(z, s)$ pairs; orange: user-defined and exchangeable at inference. With a state-conditioned flow (\subref{fig:mlo-flow}), the residual $u = \rho^{-1}(z; s)$ is abducted explicitly and $z' = \rho(u; s')$, so $s' = s \Rightarrow z' = z$ by construction.}
    \label{fig:mlo}
    \Description{Three panels. Panel a, on the left and about a third of the width, shows the problem on two tinted columns: the left column, with a thick light red border, is labelled "biased world" in bold red, the right column, with a thick light green border, "debiased world" in bold green. Each variable is a rounded card with a pictogram above its symbol. The left column shows text x as a CV document, to the left of latent z as a column vector, with structured features s as a table above z and prediction target y as a bullseye below z; the right column shows z prime to the right of z, with s prime above and y prime below it, and the counterfactual text x prime to the right of z prime, using the same pictograms. The persona on the CVs, the table header and the latent and target pictograms are tinted red in the biased world and green in the debiased world. All neighbouring cards are equally far apart. The cards of x, x prime and y prime have thick outlines. Solid arrows run from x to z, from z down to y, from s across to s prime, from z prime to x prime, and from z prime down to y prime. Dashed lines without arrowheads connect z with s, z with z prime, and z prime with s prime. On the right, two flow diagrams are stacked. Panel b, minimal latent editing: text x passes through a grey frozen encoder phi to latent z. From z, one path goes up through a blue learned reader psi to state s, through an orange user-defined operator omega S to target state s prime, and back down into a blue learned renderer rho. A second path goes straight from z to rho. Rho outputs the edited latent z prime, which goes into a grey frozen downstream predictor pi. Panel c, flow-based mapping: the same pipeline, except that z and s enter a blue learned abduction step rho inverse, which yields the residual u; rho then renders z prime from u and s prime instead of from z.}
\end{figure}
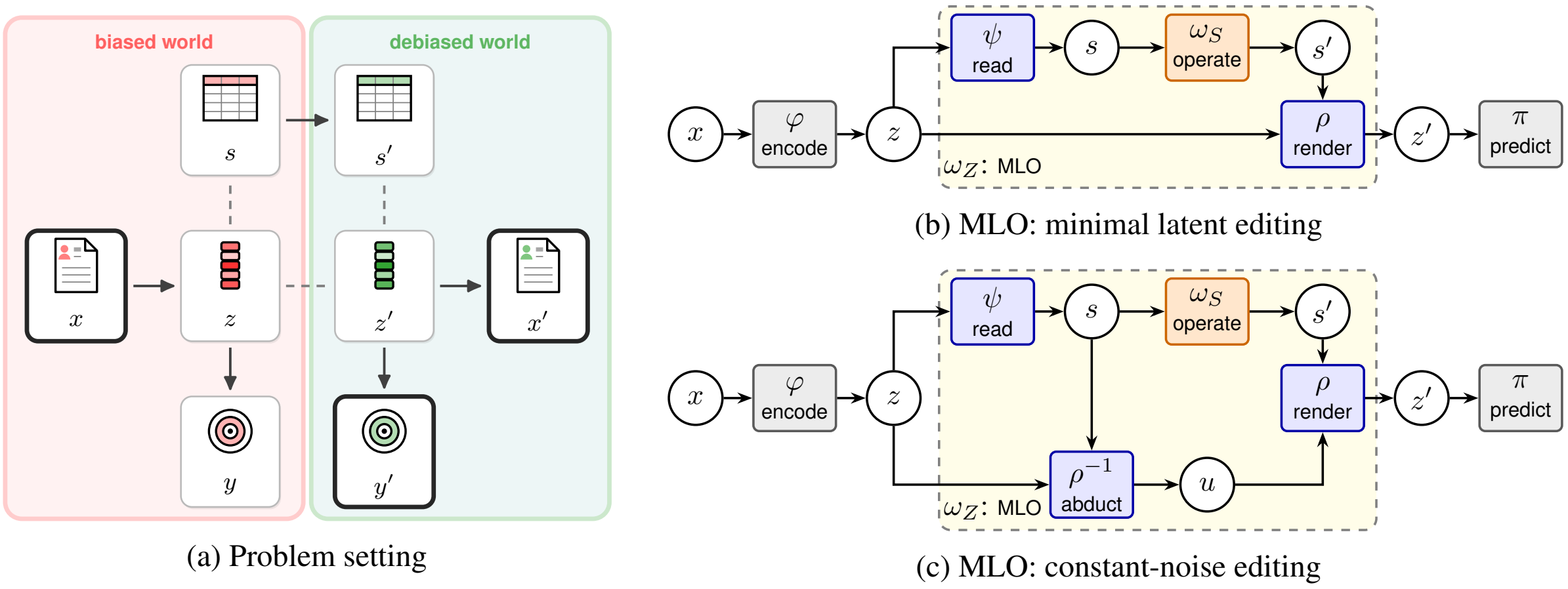

\paragraph{Contribution}
We propose \textit{modular latent-space operations} (MLOs), a pipeline that applies conceptual pre-processing operations defined on structured data to the latent space of a pre-trained encoder. An MLO consists of three modules: a learned \emph{reader} that infers a structured state from a latent representation, a user-defined \emph{operation} that transforms this state, and a learned \emph{renderer} that writes the transformed state back into the original latent representation (see Figure~\ref{fig:mlo}).
After training, both the reader and the renderer stay frozen, while the operation can be exchanged at inference without retraining either of the other two modules.
MLOs thus provide an interface between explicitly defined operations and the implicit representations of a neural encoder.
In summary, we contribute:
\begin{enumerate}
    \item \textbf{Modular latent-space operations (MLOs).} We formalize conceptual pre-processing of latent representations as the composition of a reader, a symbolic operator, and a renderer. Thus, we split pre-processing from encoding.
    \item \textbf{Two renderer families.} We propose two ways to write a state into a latent representation: \emph{minimal edits}, which change it as little as needed for the target state to be recovered, and \emph{constant-noise edits}, which abduct a state-independent residual and render it under the target state.
    \item \textbf{A controlled testbed.} We provide LLM-simulated factual and counterfactual text data sampled from a structural causal model (SCM). This data serves as a testbed that separates the errors of reading, operating and rendering.
    \item \textbf{Empirical analysis.} We compare several renderer implementations, first in isolation to evaluate their performance, then within the pipeline to assess the estimation cost and the overall effectiveness of the pipeline.
    \item \textbf{Reusable toolkit.} In order to make working with MLOs as simple and accessible as possible, we publish the pipeline as a Python package.
\end{enumerate}

\paragraph{Motivation and scope}
Bias mitigation is particularly relevant in high-stakes domains, such as algorithmic hiring, where prediction models are used to assess the qualification of applicants from texts and videos \cite{fabris_fairness_2025}.
Hiring decisions are regulated under EU anti-discrimination law \cite{weerts2023}, as they are prone to societal bias against historically disadvantaged groups \cite{intro_gender, intro_race}.
Algorithmic applicant assessment can lead to discrimination, particularly in the context of automated CV screening, where  
texts encode sensitive attributes through proxies, e.g., gendered terms \citep{de2019bias,yu2026popresume,fabris_fairness_2025}.
Related concerns arise in personalized recommendation systems, where generated text quality can vary across protected groups \citep{wang2023coffee}, and in clinical text analysis, where patient privacy must be protected \citep{abdalla2020privacy}.
We demonstrate MLOs on counterfactual fairness in algorithmic hiring with text data. However, MLOs can accommodate different fairness notions and application domains, and can be extended to other data modalities with a suitable encoder.

\section{Problem Formulation}  \label{sec:problem}

On a conceptual level, our aim is to provide a bridge between bias mitigation with structured data and latent representations of text data.
To this end, we assume that we have a suitable debiasing operation for structured data and want to learn an analogous operation in the latent space of a pre-trained encoder.

Considering Figure~\ref{fig:problem}, suppose we have a \emph{text input} $x \in \mathcal{X}$ (e.g., a CV), which contains some information about a sensitive attribute $A$ (e.g., \textit{country of origin}), and we have an \emph{encoder} $\varphi: \mathcal{X \to Z}$ to embed $x$ as a \emph{latent representation} $z \in \mathcal{Z}$. 
Additionally, we have a \emph{structured state} $s \in \mathcal S$ of some variables constituting $x$ (e.g., a tabular representation of demographics, education, and experience), for which we have defined an \emph{operator} $\omega_S: \mathcal{S \to S}$ that creates an alternate version $s'$ (e.g., a tabular counterfactual w.r.t. $A$).
The problem is to find a function $\omega_Z: \mathcal{Z \to Z}$ that, analogously to $\omega_S$, creates a debiased version $z'$ of the latent representation $z$ w.r.t. $A$. $z'$ can then be used for downstream tasks, such as the prediction of a target variable, e.g., qualification, or for text generation, such as counterfactual CVs.

\section{Modular Latent-Space Operations (MLOs)}  \label{sec:mlo}
We introduce a general pipeline to solve this problem, which consists of a \emph{reader} function $\psi: \mathcal{Z \to S}$ that infers a structured state $s$ from the latent representation $z$ and a \emph{rendering} function $\rho: (\mathcal Z \times \mathcal S) \to \mathcal Z$ that writes an arbitrary state $s$ into a latent representation $z$. The operator $\omega_S$ can thus be applied to a latent $z$ via a composition of these three modular functions. We call this composed function $\omega_Z$ a \textit{modular latent-space operation} (MLO).
\begin{gather} \label{eq:composition}
    \hat{s} = \psi(z) ; \quad \hat{s}' = \omega_S(s) ; \quad \hat{z}' = \rho(z; s') \\
    \hat{z}' = \omega_Z(z) = \rho(z; \omega_S(\psi(z)))
\end{gather}

Each function $\varphi$, $\psi$, $\omega_S$ and $\rho$ is an independent module, which can be trained or defined separately. 
This modular design allows us to change the constraint realized in $\omega_S$ without retraining or fine-tuning the encoder or any of the other modules.
We can then train a \emph{downstream predictor} $\pi: \mathcal{Z \to Y}$ to predict a target variable $y$ from $z$ (e.g., qualification), and equivalently $y'$ from $z'$, or we can apply a \emph{decoder} $\varphi^{-1}: \mathcal{Z\to X }$ to generate $x'$ from $z'$. 
This allows us to add, remove, modify, and compose different operations $\omega_Z$ on $Z$ without touching the encoder or the downstream model.

While the architecture of $\psi$ can be as simple as an MLP probe with one head for each feature in $\mathcal S$, implementing $\rho$ is more complex.
We use three constraints to define the output of $\rho$:

\begin{enumerate}
    \item \textbf{Fidelity}: \emph{A method fulfills \emph{fidelity} if the structured state $s'$ can be recovered from the output of $\rho$, i.e.,}
    \begin{equation}\label{eq:fidelity}
        \psi(\rho(z; s')) = s'.
    \end{equation}
    \item \textbf{Preservation}: \emph{A method fulfills \emph{preservation} if all features and noise in $z$ independent of $s$ are preserved. Let $\bar{\psi}: \mathcal{Z \to \bar{S}}$ be a complementary reader to $\psi$ that reads all features from $\mathcal Z$ except $\mathcal{S}$. Hence, preservation requires}
    \begin{equation}\label{eq:preservation}
        \bar{\psi}(\rho(z; s')) = \bar{\psi}(z).
    \end{equation}
    \item \textbf{Realism}: \emph{A method fulfills \emph{realism} if its output is distributed like real latents of the target state, i.e.}
    \begin{equation}
        \rho(z; s') \sim p(z \mid s')
    \end{equation}
\end{enumerate}

\noindent We divide the operationalization of these constraints into two families: \emph{minimal editing} and \emph{constant-noise editing}.

\paragraph{Minimal editing} \label{sec:edits}
A naïve way to implement the fidelity and preservation constraints is an informed residual edit $\Delta$, which is trained with two objectives and parameterized by a target state $s'$ (see Figure~\ref{fig:mlo-edit}). 

\begin{tcolorbox}[titledbox, title={MLO: Minimal editing}]
A \emph{minimal edit} renders a target state $s'$ into a latent $z$ by adding an informed residual edit $\Delta$,
\begin{equation} \label{eq:minimal}
    \hat{z}' = \rho(z; s') = z + \Delta(z; s').
\end{equation}
The edit $\Delta$ is trained such that a frozen $\psi$-like critic $\psi_c$ reads $s'$ from $\hat{z}'$ (fidelity), while $\hat{z}'$ stays as close to $z$ as possible (preservation):
\begin{equation} \label{eq:minimal_loss}
    \mathcal L_{\rho} = \textcolor{green!50!black}{\underbrace{\textcolor{black}{CE(\psi_c(\hat{z}'), s')}}_{\text{Fidelity}}} + \alpha \textcolor{green!50!black}{\underbrace{\textcolor{black}{\lVert \hat{z}' - z \rVert^2_2}}_{\text{Preservation}}},
\end{equation}
where $CE$ denotes the cross-entropy loss and $\alpha$ is a hyperparameter that weights the preservation term.
\end{tcolorbox}

This formalization comes with a caveat w.r.t. realism: it might push representations off the manifold on which the data resides in $\mathcal Z$, because the proximity term is unaware of densities in the latent space. 
As a potential solution, one could constrain the edit using optimal transport (OT), which restricts it to a structured map that moves mass between distributions at minimal cost without letting points cross or fold onto each other \citep{makkuva2020ot,bunne2023cellot}.

\paragraph{Constant-noise editing} \label{sec:flows}

Instead of finding the function that minimally edits a latent $z$, a function may abduct the residual noise $u$ of $z$ that is invariant w.r.t. $s$. This residual then replaces $z$ as an argument in the renderer (see Figure~\ref{fig:mlo-flow}).
\begin{tcolorbox}[titledbox, colframe=blue!60!black, coltitle=blue!60!black, title={MLO: Constant-noise editing}]
A \emph{constant-noise edit} abducts the residual noise $u$ of a latent $z$ that is invariant w.r.t.\ its state $s$, and renders the target state $s'$ from this residual.
Assuming $\rho$ to be an invertible function for each fixed state $s$, the edit then is
\begin{equation} \label{eq:constant_noise}
    \hat{u} = \rho^{-1}(z; s), \qquad \hat{z}' = \rho(\hat{u}; s').
\end{equation}
$\rho$ can be trained on factual $(z, s)$ pairs by minimizing the negative conditional log-likelihood plus the classification loss of its own Bayes classifier $p_\rho(s \mid z) \propto p_\rho(z \mid s)\,p(s)$,
\begin{equation} \label{eq:constant_noise_loss}
    \mathcal L_{\rho} = \textcolor{blue!60!black}{\underbrace{\textcolor{black}{-\tfrac{1}{d}\log p_\rho(z \mid s)}}_{\text{Realism}}} + \beta \,\textcolor{blue!60!black}{\underbrace{\textcolor{black}{CE(p_\rho(\cdot \mid z), s)}}_{\text{Fidelity}}},
\end{equation}
where $p(s)$ denotes the state frequencies and the hyperparameter $\beta$ weights the classification loss ($CE$).
\end{tcolorbox}

Here, since $\rho$ is invertible, $s' = s$ reconstructs the original latent $z$, which highlights the preservation constraint encoded implicitly in Equation~\ref{eq:constant_noise}. $\rho$ may be realized as a conditional normalizing flow, which is invertible for each fixed state $s$ and uses a standard Gaussian residual $u$ \citep{dinh2017realnvp,pawlowski_dscm_2020}.
The intuition behind this is to retain all information specific to the individual while changing the structured state.
We also consider an OT-based flow that favors short distances between noise samples and factual latents within each state, aiming to discourage unnecessary rearrangement and thus to simplify the mapping \citep{lipman2023flow_matching,tong2024ot_cfm}.

\section{Background and Related Work} \label{sec:background}

\paragraph{Fairness for tabular data}
A wide range of fairness notions have been proposed for prediction on tabular data, ranging from group fairness \citep{feldman2015certifying,hardt2016equality} to multi-group \citep{hebert-johnson2018} and individual-level fairness notions \citep{dwork2012fairness}.
To implement fairness constraints in machine learning pipelines, various methods have been proposed that can be grouped by whether they modify input data (pre-processing), the learning procedure (in-processing), or model predictions (post-processing) \citep{caton_fairness_2024}.
Some approaches exploit causal knowledge of the data-generating process to assess how predictions change under interventions on sensitive attributes or along unfair pathways \citep{kusner2017counterfactual,chiappa_path-specific_2019,kilbertus2017avoiding,plecko_sfm_2022}.
In this intersection, causal methods for pre-processing tabular data have been proposed \citep{plecko2024fairadapt,bothmann2023causal}.
Our goal is to transfer those notions to latent representations.

\paragraph{Latent-space manipulation}
Several research streams have evolved, aiming at learning, interpreting, and manipulating representations in latent space. 
Concept bottleneck models (CBMs), for instance, map images to explicit, interpretable concepts used for downstream prediction \citep{koh2020concept_bottleneck}, while post-hoc variants derive these concepts from pre-trained representations \citep{yuksekgonul2023posthoc}.
Text-specific CBM variants apply this principle to classification \citep{ludan2023text_bottleneck} and text generation \citep{sun2025cbllm}.
In a related line of work, causal abstraction methods aim to causally interpret black-box models to examine their functionality in latent space \citep{geiger2021abstractions,geiger2024das,wu2023cpm}.
Our work is close to this approach, while our focus is less about explaining black-box models and more about steering the latent embeddings of encoded text.  

Alongside CBMs, causal generative models build on assumed causal relations to generate data and predict how interventions change them or to generate counterfactuals \citep{sousaribeiro_fidelty_2023,kladny2024deep}. Similar to us, these generative approaches also use encoders to work with unstructured data, while our pipeline extends beyond counterfactual generation to other attribute changes, including those that do not require a causal model. 
Separately, the CEBaB dataset provides human-edited counterfactual reviews to evaluate concept effects in text \citep{abraham2022cebab}.

Focusing on the editing step, representation fine-tuning (ReFT) learns changes to a language model's hidden states to improve performance on a given task \citep{wu2024reft}.
While ReFT is structurally similar, it evaluates the success of latent edits by downstream task performance, whereas our pipeline aims to align them with the intended attribute changes in structured space.
In that regard, concept-guided methods are more closely related to our work, as they steer image generation according to user-selected concept changes \citep{kulkarni2025posthoc_generative} or optimize individual representations during downstream prediction \citep{laguna2024intervenable}. 
In contrast to both, MLO stays agnostic to the downstream task, making the pipeline more flexible.

\paragraph{Fair representation learning}
Closer to our application, work in the stream of fair representation learning aims to reduce discrimination while retaining useful information in latent space.
In this regard, approaches aim to constrain biased representations \citep{zemel_learning_2013,madras_learning_2018} or incorporate fairness into dimensionality reduction \citep{kamani_efficient_2022,perez_fair_2017}.
Our work is particularly related to work on fair variational autoencoders to suppress sensitive information in latent space \citep{louizos_variational_2016,creager_flexibly_2019}.
Both integrate the fairness objective into encoder training, whereas we separate the renderer from the fairness operation in structured space. 
Hence, in our case, unlike \citet{louizos_variational_2016}, two different structured operations can use the same renderer without retraining the latter, and contrary to \citep{creager_flexibly_2019}, we allow the encoder to be supplied, so a practitioner is not required to train it from scratch.
For text, other methods filter out, suppress, or steer protected-attribute information directly in the latent space \citep{cheng2021fairfil,ravfogel2020inlp,belrose2023leace,singh2024representation_surgery}, while we translate the changes into structured operations before we render them into the embedding. 
\citet{lemberger2024counterfactual} propose minimally disruptive interventions in latent space that share our preservation aim but focus on counterfactual estimation, whereas we permit arbitrary fairness operations to be implemented in structured space.
MUtE~\citep{saillenfest2026mute} is particularly close to our state flow approach described in Section~\ref{sec:flows}, as it learns invertible transformations between latent embeddings and a shared noise space for a specified concept.

\paragraph{Flow and optimal transport.} 
Similarly, flow methods were applied to latent-space editing \citep{esser2020iin}, with applications to image and text style editing \citep{abdal2021styleflow,yan2023matte}.
Flows have also been integrated into pipelines for counterfactual text augmentation to reduce demographic bias \citep{tokpo2024fairflow}.
Equivalently, optimal transport was applied for the estimation of counterfactuals \citep{dance2024cocycles,desousaribeiro2025dynamic_ot} and was extended to implement group level or individual level fairness notions \citep{delara2024transport,gordaliza_obtaining_2019}.
MLO allows the integration of both flow- and OT-based methods and we evaluate their performance in our experiments.

\section{Experiment: Latent Counterfactual Intervention} \label{sec:experiment}

To demonstrate the feasibility of MLOs, we conduct an experiment for a deliberately complex operation $\omega_S$: generating a counterfactual $s'$ to $s$ via abduction-action-prediction on a structural causal model (SCM). The goal is to test whether we can compose a latent operation $\omega_Z$ that realizes $\omega_S$ in the latent space of a frozen encoder, while $\psi$ and $\rho$ are learned once from factual data only. The domain of this experiment is algorithmic hiring, where we want to mitigate bias in the prediction of a target variable (qualification) from a text input (a CV) w.r.t. a sensitive attribute (region of origin). For the sake of clean effect isolation and overall evaluation, we construct a controlled environment with synthetic data. Unlike in real-world data settings, where we have $(x,s,y)$ at most, simulation provides access to the true counterfactual data $(x',s',y')$ for every evaluation unit.
Therefore, we use a data generation pipeline based on LIBERTy \cite{toker_liberty_2026}, which supplies an approximation of text-based counterfactuals: we first construct an SCM, then we use it to sample a structured dataset of states $s$. Finally, we use an LLM to create a text CV $x$ from each simulated observation.

\subsection{Synthetic Data}
\paragraph{Structural Causal Model} \label{sec:scm}
We construct an SCM inspired by the \emph{Standard Fairness Model} \cite{plecko_sfm_2022}\footnote{We use an adapted version of the SFM where we assume that \texttt{O} and \texttt{T} are independent root nodes, hence $\texttt{O}\perp\texttt{T}$.}. At its core, the SCM consists of \emph{region of origin} as sensitive attribute $A$, which we denote with \texttt{O}, \emph{qualification} as target variable \texttt{Y}, \emph{education} as mediator \texttt{W} and \emph{talent} as confounder \texttt{T} (see Figure~\ref{fig:simple_scm}). 
However, this condensed SCM complicates the controlled generation of detailed CVs which is why we adapt it to a more granular data generation process (see Figure~\ref{fig:complex_scm}). 
We split \emph{education} into \emph{university rank} \texttt{U} and \emph{degree} \texttt{D}. 
Furthermore, we define \emph{talent} \texttt{T} as a latent variable that is not exposed during training, but only through its influence on four \emph{proxies}, $\texttt{P}_{1,2,3,4}$: \emph{completed projects}, \emph{learning speed}, \emph{ability to solve hard problems} and \emph{being sought out for advice}. 
Additionally, we model an independent predictive variable \emph{motivation} \texttt{M} with a direct effect on \texttt{Y}, which we assume to be unobserved during inference, i.e. not included in $s$.
Since $\psi$ cannot read it, \texttt{M} ends up in the residual of $z$ and makes it predictive of \texttt{Y}, so a latent operation that overwrites the residual visibly loses predictive information.
\texttt{O} has four categories (world regions), all other variables have three levels. \texttt{O}, \texttt{T} and \texttt{M} are roots; every other variable is a rounded and clipped linear mechanism of its parents with Gaussian noise. 
All edges beginning in \texttt{O} are considered unfair. 
Since \texttt{T} and \texttt{M} are not descendants of \texttt{O}, an intervention on \texttt{O} leaves them and the proxies unchanged. 
The exact functional forms and parameters of the SCM are described in Appendix~\ref{app:simulation}.

\begin{figure}
    \centering
    \begin{subfigure}[b]{0.48\textwidth}
        \centering
        \begin{tikzpicture}
    \node[scmnode]   (O) at (0, 1)  {$\texttt O$};
    \node[scmhidden] (T) at (0, -1) {$\texttt T$};
    \node[scmnode]   (W) at (1, 0)    {$\texttt W$};
    \node[scmnode]   (Y) at (2.25, 0)    {$\texttt Y$};
    \draw[scmspurious] (O) -- (W);
    \draw[scmspurious] (O) to[bend left=20] (Y);
    \draw[scmedge] (T) -- (W);
    \draw[scmedge] (T) to[bend right=20] (Y);
    \draw[scmedge] (W) -- (Y);
\end{tikzpicture}
        \caption{Simple SCM conceptualizing the causal relationships between \emph{region of origin} \texttt{O}, \emph{qualification} \texttt{Y}, \emph{education} \texttt{W} and \emph{talent} \texttt{T} as confounder. Red edges represent spurious paths from \texttt{O} to \texttt{Y}.}
        \label{fig:simple_scm}
    \end{subfigure}
    \hfill
    \begin{subfigure}[b]{0.48\textwidth}
        \centering
        \begin{tikzpicture}
    \node[scmnode]   (O) at (0, 2.4)  {$\texttt O$};
    \node[scmhidden] (T) at (0, 0) {$\texttt T$};
    \node[scmnode]   (D) at (1.25, 1.8)  {$\texttt D$};
    \node[scmnode]   (U) at (1.25, 0.6) {$\texttt U$};
    \node[scmnode]   (Y) at (2.5, 1.2)  {$\texttt Y$};
    \node[scmout]   (M) at (2.5, 0) {$\texttt M$};
    \node[scmout]   (P) at (-1.25, 0) {$\texttt P_j$};
    \draw[scmspurious] (O) -- (D);
    \draw[scmspurious] (O) -- (U);
    \draw[scmspurious] (O) to[bend left=30] (Y);
    \draw[scmedge] (T) -- (D);
    \draw[scmedge] (T) -- (U);
    \draw[scmedge] (T) to[bend right=30] (Y);
    \draw[scmedge] (D) -- (Y);
    \draw[scmedge] (U) -- (Y);
    \draw[scmedge] (M) -- (Y);
    \draw[scmedge] (T) -- (P);
\end{tikzpicture}
        \caption{More realistic version of the SCM splitting \emph{education} into \emph{university rank} \texttt{U} and \emph{degree} \texttt{D} and including talent-proxies $\texttt{P}_j$. \emph{Motivation} \texttt{M} is an independent root with a direct effect on \texttt{Y}.}
        \label{fig:complex_scm}
    \end{subfigure}
    \caption{SCM used for data generation. The dashed node \texttt{T} is latent (not verbalized) and only observable through its proxies.}
    \label{fig:scm}
    \Description{Two causal graphs side by side. Left, the simple model: region of origin O has red arrows to education W and to qualification Y. Talent T, drawn as a dashed grey node, has black arrows to W and Y; W has a black arrow to Y. Right, the detailed model: O has red arrows to degree D, university rank U and Y. The dashed node T has black arrows to D, U, Y and to a proxy node left of it. D and U have black arrows to Y, motivation M has a single black arrow to Y.}
\end{figure}

\paragraph{LLM Generation} \label{sec:data}
We sample $N = 4{,}000$ units from the SCM. Each unit consists of the variable set $V =\{\texttt{O,T,D,U,P}_1 \texttt{,P}_2,$ $\texttt{P}_3 \texttt{,P}_4 \texttt{,M,Y}\}$, of which the state $s = (\texttt{O,T,D,U})$ is the subset of all variables playing a role in the causal structure between \texttt{O} and \texttt{Y}, with $|\mathcal S| = 108$ possible states. We then use GPT-5.4 at temperature 0 to create a CV of 280--320 words from each unit's variables except \texttt{T} and \texttt{Y}. These two variables are left out, since they are supposed to be latent during generation.
We further prohibit the LLM to use explicit fact namings such as \emph{``I am moderately talented''} or \emph{``I am not qualified''}. \texttt{O} is rendered as a concrete country of the region, \texttt{D}, \texttt{U} and $\texttt{P}_1$ (completed projects) as stated facts, and $\texttt{P}_2$, $\texttt{P}_3$, $\texttt{P}_4$ and \texttt{M} only as behavioral evidence (shown, never stated), with three phrasings per level.
In order to keep the texts diverse, we pair each unit with a style template and a persona, drawn independently of the state and taken from pools of 50 templates and 100 personas, which were themselves generated by the LLM from seed statements and job titles. All draws are seeded per unit, so a counterfactual text reuses the template, persona and phrasing of its factual text\footnote{The full simulation pipeline with text examples for the template, persona and CV generation prompts are provided in Appendix~\ref{app:simulation}. Examples also include factual and counterfactual CVs for illustration.}.

The units are split into a training pool of 3,000 and 1,000 evaluation units. No component is trained on counterfactual data. Within the training set, the reader $\psi$ may only see the true states of a subset $T_1$ of 2,000 units, and an independent evaluation reader $\psi_{\mathrm{eval}}$ only those of a disjoint subset $T_2$. $T_2$ consists of the remaining 1,000 training units and the evaluation units.
The evaluated task is the transformation of a latent $z$, such that it represents a counterfactual state $s'$. Since the noise of every unit is known, the counterfactual state $s'$ is simulated exactly for every test unit and every intervention $do(\texttt{O} = k)$, $k \in \{0,\dots,3\}$. For each evaluation unit an actual counterfactual CV $x'$ is generated.
Additionally, half of the factual evaluation set is re-rendered with a held-out paraphrase of the codebook for the reader robustness check. We call the original wording set $\mathcal{V}_A$ and the held-out wording set $\mathcal{V}_B$.
The dataset is available at \href{\dataurl}{Kaggle}.

\subsection{Metrics} \label{sec:metrics}

The results of our demonstration experiment are supposed to assess five claims. The first three refer to the constraints defined in Section~\ref{sec:mlo}, while the other two concern the evaluation of the entire MLO pipeline:

\paragraph{Fidelity}
Different renderers $\rho(z; s)$ can be trained to create latent instances representing the state $s$ faithfully. We measure this as the per-variable accuracy of $\psi_\mathrm{eval}(\hat{z}')$ against the target state $s'$ on $\{\texttt{O,D,U}\}$ and as their joint accuracy.

\paragraph{Preservation}
Instances created by $\rho(z; s)$ and $\rho(z; \omega_S(s))$ do not differ in features that are not touched by $\omega_S$. We quantify this with the accuracy of $\psi_\mathrm{eval}(\hat{z}')$ on $\{\texttt{T,M}\}$. The motivation \texttt{M} is not part of $s$ and never seen by $\rho$, so it should be held constant implicitly. \texttt{T} should be preserved explicitly, as it is not a descendant of \texttt{O} and thus unchanged by $\omega_S$.

\paragraph{Realism}
$\rho$ produces a latent $\hat{z}' \in \mathcal{Z}$ that is on the manifold of the original data. We quantify this against the unit's own real target latent $z' = \varphi(x')$ using two measures: \emph{gap closed} is the fraction of the Euclidean distance between $z$ and $z'$ that $\hat{z}'$ closes (0 for no edit, 1 for $\hat{z}' = z'$), and \emph{shift} is the length of the edit relative to that distance (0 for no edit, 1 for an edit as long as the real one, in whatever direction).
\begin{equation}
    \text{gap closed} = 1 - \frac{\lVert \hat{z}' - z' \rVert_2}{\lVert z' - z \rVert_2}; \quad
    \text{shift} = \frac{\lVert \hat{z}' - z \rVert_2}{\lVert z' - z \rVert_2}
\end{equation}
Together they fix the triangle spanned by $z$, $\hat{z}'$ and $z'$ (Figure~\ref{fig:res_proximity}). Part of the distance cannot be closed by any edit: the counterfactual text $x'$ is a new generation of the LLM, so $\varphi(x')$ also differs from $\varphi(x)$ in wording that no state describes.

\paragraph{Downstream Performance}
The latents $\hat{z}'$ produced by $\rho$ can be used to adequately predict a target variable $Y$ or apply a decoder $\varphi^{-1}: \mathcal{Z\to X }$ to generate a counterfactual CV, $x'$. We evaluate both but constrain the reporting in the main text to downstream prediction of $Y$ and report decoding results in Appendix~\ref{app:decoder}. For downstream prediction, we fit an MLP $\pi: \mathcal{Z \to Y}$ on the factual training latents $z$ and apply it to the edited latents $z'$. We report its accuracy against the counterfactual outcome \texttt{Y'} and its agreement with the prediction $\pi(z)$ on the unedited latent, i.e. how often the edit leaves the decision unchanged.
Since the intervention changes the outcome of 40\,\% of the units ($\texttt{Y'} \neq \texttt{Y}$), a high agreement indicates that the edit is too weak to change the decision.
For the downstream debiasing effect, we apply the same intervention $do(\texttt{O} = 3)$ to all units and evaluate against each unit's simulated outcome under it, $\texttt{Y'}_{\texttt{O} = 3}$. Since \texttt{O} is a root and \texttt{T} and \texttt{M} do not depend on it, $\texttt{Y'}_{\texttt{O} = 3}$ has the same distribution in every factual region. We measure the remaining disparity using Cram\'{e}r's $V$ of the factual region and the predicted class.

\paragraph{Estimation Sufficiency}
A reader $\psi$ can be trained to obtain sufficiently adequate estimations $\hat{s} \in \mathcal S$ to use them during $\rho$-training and for inference. We report the per-variable accuracy of $\psi$ on the factual evaluation texts, and the joint accuracy and negative log-likelihood (NLL) over $s$. Since \texttt{T} is never verbalized and only reaches the text through its proxies, the accuracy of its head is bounded at $93.6\,\%$ by the Bayes-optimal prediction. In order to assess the robustness of $\psi$ against wording, we additionally evaluate it on the 500 units of $\mathcal{V}_B$.
We quantify the estimation gap by fitting every $\rho$ with both the true states $s$ and the out-of-fold readings $\psi(z)$, and testing it at three levels of estimation: with the true counterfactual state $s'$, with the operator applied to the true source state, $\omega_S(s)$, and with the operator applied to the reading, $\omega_S(\psi(z))$. 
This separates the reading error of $\psi$ from the error of $\omega_S$. Training on true states and testing with $s'$ is the privileged reference, training and testing on $\psi(z)$ the deployment setting.

\subsection{Conditions} \label{sec:conditions}
We compare six renderers $\rho$ conditioned on $s$. The first four correspond to the implementations discussed in Section~\ref{sec:mlo}.
\begin{enumerate}
    \item \textbf{(Minimal) Editor}: The editor adds a learned shift to the latent (Equations~\ref{eq:minimal} and~\ref{eq:minimal_loss}). It is trained on random targets $s' \sim \mathrm{Uniform}(\mathcal S)$, so that a critic reader, fitted on the same training states, reads $s'$ in $\hat{z}'$. A proximity penalty keeps the shift small.
    \item \textbf{OT editor}: Following \citet{makkuva2020ot}, the \textit{optimal transport} (OT) editor is trained like the minimal editor, but replaces the residual edit $\Delta$ in \eqref{eq:minimal} with the gradient of a potential $\Phi_{s'}$ that is convex in $z$ for every target state $s'$, parameterized as an input-convex neural network:
    \begin{equation*} \label{eq:ot_edit}
        \hat{z}' = \rho(z; s') = \nabla_z \Phi(z; s')
    \end{equation*}
    The map is trained with the same objective $\mathcal L_\rho$ as the minimal edit.
    The convexity restricts $\rho$ to maps of the form of an OT map, i.e. monotone maps that do not let latents cross or fold onto each other.
    \item \textbf{State flow}: We estimate the constant-noise edit (Equations~\eqref{eq:constant_noise} and~\ref{eq:constant_noise_loss}) with a conditional normalizing flow with eight affine coupling blocks. It infers the residual $\hat{u} = \rho^{-1}(z; s)$ and renders it under the target state, $\hat{z}' = \rho(\hat{u}; s')$.
    \item \textbf{OT flow}:
    We also consider an OT-based flow that favors short distances between noise samples and factual latents within each state, aiming to discourage unnecessary rearrangement and thus to simplify the mapping \citep{lipman2023flow_matching,tong2024ot_cfm}.
    To learn this controlled mapping, we train a function $v$ to predict the direction and speed of movement along the straight line connecting each pair. The edit thus remains as in \eqref{eq:constant_noise}, while the objective \eqref{eq:constant_noise_loss} turns into:
    \begin{gather*} \label{eq:ot_flow_objective}
        z_t = (1-t)u + tz, \qquad t \sim \mathcal U(0,1), \\
        \mathcal L_\rho = \frac{1}{d}\left\lVert v(z_t,t;s)-(z-u)\right\rVert_2^2,
    \end{gather*}
    where $u$ denotes Gaussian noise and $d$ is the latent dimension.
    \item \textbf{State effect}: This closed-form baseline adds the difference of two state effects, $\hat{z}' = z + m(s') - m(s)$. Here $m$ is a ridge regression of $z$ on the one-hot state, so each level shifts the latent by a fixed vector. This method is inspired by LEACE \cite{belrose2023leace}, but uses an arbitrary state as target instead of concept erasure.
    \item \textbf{Group OT}: This closed-form baseline moves the latent by the Gaussian optimal-transport map between $p(z \mid \texttt{O})$ and $p(z \mid \texttt{O}')$ \citep[cf.][]{singh2024representation_surgery}. It uses only the region of origin and ignores the other variables.
\end{enumerate}
As references for the renderers, we use the \textbf{identity} $\hat{z}' = z$ as a zero point for every metric, a \textbf{constant direction} $\hat{z}' = z + \mathbb E[z \mid \texttt{O} = k] - \mathbb E[z]$ as a naïve baseline, and the latent of the \textbf{real counterfactual text} $\varphi(x')$ as an evaluation hook: performing better than a real latent on single metrics indicates off-manifold edits in favor of this metric, performing worse indicates an incomplete operation.

This setup is able to evaluate and demonstrate the mechanisms and orderings of single effects in the MLO pipeline. However, the magnitudes of the results do not generalize beyond this simulation. In order to assess the real-world utility of the MLO approach, experiments on real-world data are required.
The reader is evaluated in Section~\ref{sec:res_reader}. Fidelity, preservation, realism, and downstream performance are assessed for the isolated renderer (Section~\ref{sec:res_renderer}), estimation sufficiency and downstream debiasing effect for the full pipeline (Section~\ref{sec:res_mlo}).

Unless noted otherwise, all metrics are computed on the 1,000 evaluation units and reported as mean over five seeds of $\psi$ and $\rho$. The evaluation reader $\psi_{\mathrm{eval}}$ and the downstream predictor $\pi$ are fitted with one seed.
\section{Results} \label{sec:results}

We split the evaluation of our pipeline into three parts. The first subsection gives an overview of the training results of the module $\psi$, the second evaluates $\rho$ in isolation, and the third assesses the full MLO pipeline, in which the estimation errors of $\psi$ and $\omega_S$ propagate to the latent counterfactuals and the downstream predictions.

\begin{table}
    \centering
    \footnotesize
    \setlength{\tabcolsep}{4pt}
    \caption{Reader accuracy (\%) on the test set for EmbeddingGemma-300m at $d = 768$, with joint accuracy and NLL over $s = (\texttt{O,T,D,U})$. $\psi$: mean over five seeds, each averaging five fold readers fitted on 1,600 of its 2,000 units. $\psi_{\mathrm{eval}}$: seed 0, cross-fitted over its own 2,000 units, every evaluation unit is read by the fold-reader that did not see it.
    Robustness against paraphrasing: $\mathcal V_A$ consists of 1,000 units using the same wording as the training data, $\mathcal V_B$ consists of 500 evaluation units rendered with a paraphrased codebook.}
    \label{tab:res_reader}
    \begin{tabular}{@{}lrrrrrrrr@{}}
        \toprule
        Wording & Reader & \texttt{O} & \texttt{T} & \texttt{D} & \texttt{U} & \texttt{M} & Joint acc.\ $\uparrow$ & Joint NLL $\downarrow$ \\
        \midrule
        $\mathcal V_A$ & $\psi$ & 99.6 & 83.7 & 99.9 & 99.0 & -
        & 82.7 & 0.454 \\
        & $\psi_{\mathrm{eval}}$ & 99.4 & 81.0 & 99.8 & 98.7 & 74.0 & 79.2 & 0.556 \\
        \midrule
        $\mathcal V_B$ & $\psi$ & 99.2 & 83.3 & 99.9 & 94.1 & -
        & -- & -- \\
        & $\psi_{\mathrm{eval}}$ & 99.2 & 77.6 & 100.0 & 92.2 & 65.6 & -- & -- \\
        \bottomrule
    \end{tabular}
\end{table}

\subsection{Reader Evaluation ($\psi$)} \label{sec:res_reader}

\paragraph{Setup}
To obtain the latent representation $z = \varphi(x)$, we use the frozen pre-trained encoder EmbeddingGemma-300m \cite{embedding_gemma_2025} with latent width $d=768$, which was the best encoder in preliminary trials against Nomic Embed v1.5 \cite{nussbaum2024nomic} and Qwen3-Embedding-0.6B \cite{qwen3embedding} across several latent widths (see Appendix~\ref{app:encoder}).
The reader $\psi$ is implemented as an MLP trunk with two hidden layers and one softmax head for each variable of $s = (\texttt{O,T,D,U})$. 
Instead of a point estimate, $\psi$ returns a distribution over states. 
To avoid data leakage during later $\rho$-training, $\psi$ is cross-fitted over the five folds of the training data subset $T_1$. 
To have an independent instrument evaluating the fidelity of the pipeline (see Section~\ref{sec:res_mlo}), we train an evaluation reader $\psi_{\mathrm{eval}}(s \mid z)$ with the same hyperparameters on the disjoint subset $T_2$. Additionally, $\psi_{\mathrm{eval}}$ has a head classifying \texttt{M} to measure the preservation of hidden features. See Appendix~\ref{app:encoder_reader} for technical details.

\paragraph{Evaluation}
We evaluate $\psi$ with the accuracies and the NLL defined in Section~\ref{sec:metrics}, on the factual evaluation texts and on the paraphrased units $\mathcal{V}_B$. The results are in Table~\ref{tab:res_reader} and we provide further details in Appendix~\ref{subsec:res_robustness}.

The accuracies of \texttt{O, D} and \texttt{U} are high, which is expected, since region of origin, university degree, and university rank are explicitly mentioned in all texts. \texttt{T} underperforms its Bayesian upper bound (93.6\,\%) by $\sim 10$ points. \texttt{M} has a particularly low accuracy compared to the other features.
The readings of $\mathcal{V}_B$ are almost equally good as the readings of the training wording $\mathcal{V}_A$, indicating strong robustness against paraphrasing. However, there are clear differences for \texttt{U} ($\ge 4.9$ points) across readers, as well as \texttt{M} (8.4 points) and \texttt{T} (3.4 points) in the evaluation readings, which indicates that the reader relies on specific lexical patterns to classify these concepts.
In conclusion, $\psi$ and $\psi_\mathrm{eval}$ learned to read structured features from $\mathcal{Z}$ with wording as a helping signal for \texttt{U} and especially \texttt{M}.

\subsection{Renderer Evaluation ($\rho$)} \label{sec:res_renderer}

\begin{table}
    \centering
    \footnotesize
    \setlength{\tabcolsep}{2.5pt}
    \caption{Renderers: at test time, $\rho$ gets the true source state $s$ and the true counterfactual state $s'$ instead of $\psi(z)$ and $\omega_S(\psi(z))$. Fidelity: accuracy (\%) of $\psi_{\mathrm{eval}}(\hat{z}')$ against the target state, jointly over $s$ and per variable. Preservation: accuracy (\%) of $\psi_{\mathrm{eval}}$ on $\texttt T$ and $\texttt M$, which should not change. Realism: fraction of the distance to $\varphi(x')$ closed and shift of the edit relative to that distance. Downstream: accuracy (\%) of $\pi(\hat{z}')$ against $\texttt{Y'}$ and agreement (\%) with $\pi(z)$.}
    \label{tab:res_true_target}
    \begin{tabular}{@{}lrrrrrrrrrr@{}}
        \toprule
        & \multicolumn{4}{c}{Fidelity $\uparrow$} & \multicolumn{2}{c}{Preservation $\uparrow$} & \multicolumn{2}{c}{Realism} & \multicolumn{2}{c}{Downstream} \\
        \cmidrule(lr){2-5} \cmidrule(lr){6-7} \cmidrule(lr){8-9} \cmidrule(lr){10-11}
        Method & Joint & \texttt{O} & \texttt D & \texttt U & \texttt T & \texttt M & gap closed $\uparrow$ & shift & \texttt{Y'} acc.\ $\uparrow$ & agree \\
        \midrule
        \multicolumn{11}{@{}l}{\emph{Minimal edit}} \\
        Editor          & \textbf{96.0} & 99.1 & 99.9 & 100.0 & \textbf{97.0} & 71.2 & 0.128 & 0.429 & \textbf{65.2} & 67.1 \\
        OT editor       & 95.1 & 98.9 & 99.9 & 100.0 & 96.3 & 65.2 & 0.154 & 0.503 & 64.6 & 64.4 \\
        \multicolumn{11}{@{}l}{\emph{Constant-noise edit}} \\
        State flow      & 76.2 & 98.7 & 99.4 & 95.5 & 81.2 & 73.6 & \textbf{0.199} & 0.522 & 63.1 & 62.5 \\
        OT flow         & 76.3 & 99.7 & 99.7 & 96.2 & 79.6 & 73.1 & 0.134 & 0.857 & 63.9 & 59.6 \\
        \multicolumn{11}{@{}l}{\emph{Closed form}} \\
        State effect    & 80.4 & 99.9 & 99.7 & 98.2 & 82.1 & \textbf{74.7} & 0.188 & 0.598 & 64.9 & 58.2 \\
        Group OT        & 27.0 & 99.8 & 55.0 & 57.3 & 75.9 & 71.6 & 0.160 & 0.802 & 61.6 & 62.6 \\
        \midrule
        Real $z' = \varphi(x')$    & 81.9 & 98.9 & 100.0 & 99.3 & 83.4 & 74.3 & 1    & 1     & 64.8 & 56.9 \\
        Identity $\hat{z}' = z$     &  0.1 &  0.3 & 56.5 & 51.1 & 81.0 & 74.0 & 0     & 0     & 49.4 & 100  \\
        Constant direction    & 13.0 & 48.5 & 56.1 & 50.5 & 81.1 & 74.3 & 0.097 & 0.343 & 55.5 & 76.3 \\
        \bottomrule
    \end{tabular}
\end{table}

\paragraph{Setup} \label{sec:renderer}
We compare the six renderers and the reference baselines described in Section~\ref{sec:conditions}.
No renderer sees $\omega_S$ or an intervention in training, so operators are exchanged at test time without retraining. Every renderer is fitted on all 3,000 training units, once with the true states and once with the out-of-fold readings $\psi(z)$, with five seeds each.
The hyperparameters of the four learned renderers are selected by a small grid search on the training data. Its objective selects the lowest energy distance to a unit's counterfactual text encoding within 5 points of the best state fidelity. The procedure and all configurations are given in Appendix~\ref{app:results_mlo}.

At test time, every evaluation unit is edited under its own intervention $do(\texttt{O} = k)$, the one under which its counterfactual text $x'$ was generated.
This part of the experiment tests $\rho$ in isolation by using true source state $s$ and the true counterfactual state $s'$ instead of $\psi(z)$ and $\omega_S(\psi(z))$, so all test time errors can be clearly attributed to the renderer. The renderers are trained on $\psi(z)$.
Table~\ref{tab:res_true_target} provides an overview of all results.

\begin{figure}
    \centering
    \begin{subfigure}[b]{0.48\textwidth}
        \centering
        \includegraphics[width=.9\linewidth]{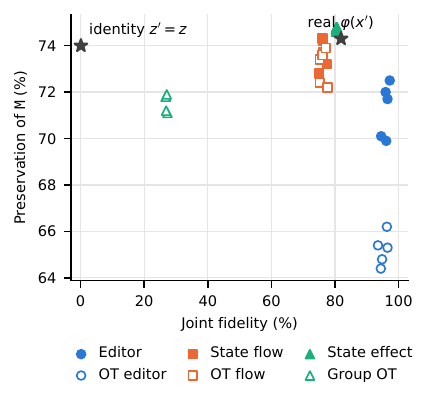}
        \caption{Fidelity against preservation of $\texttt M$, with identity and $\varphi(x')$ as reference points. One point per renderer and seed. Minimal edits reach the highest fidelity, the OT editor at a clear loss of $\texttt M$. Constant-noise edits and the state effect preserve $\texttt M$ best.}
        \label{fig:res_tradeoff}
    \end{subfigure}
    \hfill
    \begin{subfigure}[b]{0.48\textwidth}
        \centering
        \includegraphics[width=.9\linewidth]{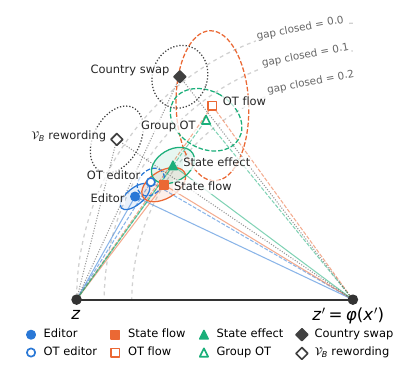}
        \caption{Triangle spanned by $z$, the edit $\hat{z}'$ and the real counterfactual latent $z'$, with $\lVert z' - z \rVert_2$ scaled to 1 per unit: each marker lies at the mean distances from $z$ and $z'$ over units and seeds. Ellipses illustrate the standard deviation. Country swap and $\mathcal{V}_B$ illustrate the orthogonal shift of same-state edits. Graphically close renderers in the figure do not suggest similar representations $\hat{z}'$.}
        \label{fig:res_proximity}
    \end{subfigure}
    \caption{Fidelity, preservation and realism of renderers tested in isolation (true $s$ and $s'$).}
    \label{fig:res_latent}
    \Description{Two plots side by side. Left, a scatter plot of joint fidelity on the x-axis, 0 to 100 percent, against preservation of M on the y-axis, 64 to 75 percent, with one marker per renderer and seed. Two dark stars mark the references: identity z prime equals z in the top left at 0 percent fidelity and 74 percent preservation, and the real latent phi of x prime in the top right at about 82 and 74 percent. State effect lies next to the real latent. State flow and OT flow cluster at about 76 percent fidelity and 72 to 74 percent preservation. Editor lies at the far right at about 96 percent fidelity and 70 to 72.5 percent preservation, OT editor at the same fidelity but well below it at 64 to 66 percent preservation. Group OT lies apart at about 27 percent fidelity and 71 to 72 percent preservation. Right, a triangle diagram with a horizontal base from z on the left to the real counterfactual latent z prime on the right. Each renderer and two references are drawn as a marker above the base, connected by lines to both ends, and surrounded by an ellipse showing the standard deviation. Dashed grey arcs labelled gap closed 0.0, 0.1 and 0.2 rise from the base near z and curve upwards to the right. All markers lie on or between the outer arcs, above the left half of the base. Editor, OT editor, State flow and State effect form a low cluster with small ellipses, in this order from left to right. Group OT and OT flow lie much higher, with larger ellipses, and the OT flow ellipse is the tallest. The references V B rewording, on the left at medium height, and country swap, at the top, have large dotted ellipses.}
\end{figure}

\paragraph{Fidelity}
\texttt{O} is realized accurately by every $\rho$-implementation. The Gaussian group OT performs notably worse on the mediators, which is expected, since it does not realize their change but only shifts the distribution of each \texttt{O}-group. 
The joint accuracy of the constant-noise edits and the state effect (76--80\,\%) comes close to that of the real target latents (81.9\,\%). The minimal edits even exceed it (95--96\,\%), mainly because they write \texttt{T} far more clearly than any real text. Since they close no more of the gap to $\varphi(x')$ than the state flow or the state effect, they seem to trick the reader by influencing the state through features that it picks up, but not in the way real texts do. See Figure~\ref{fig:res_tradeoff} for an overview.

\paragraph{Preservation}
\texttt{M} is read best after the state effect edit with 74.7\,\% accuracy, which is slightly higher than the real target and the unedited latent. The flows, the group OT and the editor stay within about 3 points of these references, so they keep \texttt{M} largely intact. Only the OT editor clearly deviates ($-9.1$ points).
For \texttt{T}, there is a different pattern: the minimal edits overshoot $\varphi(x')$ by 13--14 points, indicating off-manifold edits. The constant-noise edits lose 2--4 points, while the group OT, which does not condition on \texttt{T}, is less accurate ($-7.5$ points). See Figure~\ref{fig:res_tradeoff} for an overview.

\paragraph{Realism}
All renderers stay far from the unit's own counterfactual latent and close less than 20\,\% of the gap (Figure~\ref{fig:res_proximity}). The state flow comes closest, followed by the closed-form edits. The OT flow and the minimal edits close a similarly small part (13--15\,\%). The similar values hide different edits: the OT flow moves about twice as far as the editor (shift 0.86 vs. 0.43) for about the same gap closed. Figure~\ref{fig:res_proximity} reveals that the OT flow produces a broader distribution of $\hat{z}'$ estimates that partially spreads away from $\varphi(x')$: 12\,\% of its edits move further off that direction than the whole distance from $z$ to $\varphi(x')$.
A text re-generated with another country of the same region or with held-out wording ($\mathcal{V}_B$) moves the representation in an orthogonal direction, so it does not change the \emph{gap closed} metric. 
Part of the remaining distance cannot be closed by any edit, since $\varphi(x')$ also differs from $\varphi(x)$ in wording that no state describes. Experiments with a decoder $\varphi^{-1}$ support this hypothesis (see Appendix~\ref{app:decoder} for details and an example).

\paragraph{Downstream prediction}
All renderers reach very similar accuracies (61.6--65.2\,\%) far above the unedited latents (49.4\,\%) and the constant direction (55.5\,\%; see Table~\ref{tab:res_true_target}). The editors match the accuracy of $\pi(\varphi(x'))$, while maintaining higher agreement with $\pi(z)$. In general, the $\pi(z)$-agreement of the renderers is higher than that of the encoded counterfactual, which might be a side-effect of their preservation objective. The state effect, which does not use an explicit preservation objective, comes closest to the agreement of the real target latents (58.2\,\%).

\subsection{Pipeline Evaluation} \label{sec:res_mlo}

\begin{table}
    \centering
    \footnotesize
    \setlength{\tabcolsep}{3pt}
    \caption{Estimation gap. Joint fidelity (\%) and downstream accuracy (\%) of each renderer (mean over five seeds) trained with true states or estimated $\psi(z)$, and tested with the true counterfactual state $s'$ (no operator, true source state), the operator on the true state $\omega_S(s)$, or the operator on the reading $\omega_S(\psi(z))$. $s$ / $s'$ is the privileged reference, $\psi(z)$ / $\omega_S(\psi(z))$ the deployment setting.}
    \label{tab:res_estimation}
    \begin{tabular}{@{}lrrrrrrrrrrrr@{}}
        \toprule
        & \multicolumn{6}{c}{Joint fidelity $\uparrow$} & \multicolumn{6}{c}{$\texttt{Y'}$ acc.\ $\uparrow$} \\
        \cmidrule(lr){2-7} \cmidrule(lr){8-13}
        Train & \multicolumn{3}{c}{true $s$} & \multicolumn{3}{c}{$\psi(z)$} & \multicolumn{3}{c}{true $s$} & \multicolumn{3}{c}{$\psi(z)$} \\
        \cmidrule(lr){2-4} \cmidrule(lr){5-7} \cmidrule(lr){8-10} \cmidrule(lr){11-13}
        Test & $s'$ & $\omega_S(s)$ & $\omega_S(\psi(z))$ & $s'$ & $\omega_S(s)$ & $\omega_S(\psi(z))$ & $s'$ & $\omega_S(s)$ & $\omega_S(\psi(z))$ & $s'$ & $\omega_S(s)$ & $\omega_S(\psi(z))$ \\
        \midrule
        Editor       & 98.4 & 46.6 & 39.4 & 96.0 & 45.4 & 38.8 & 66.1 & 64.4 & 61.6 & 65.2 & 63.9 & 61.2 \\
        OT editor    & 96.7 & 46.0 & 39.2 & 95.1 & 45.2 & 38.7 & 65.0 & 63.5 & 61.4 & 64.6 & 63.2 & 61.2 \\
        State flow   & 75.8 & 38.0 & 37.2 & 76.2 & 38.2 & 37.4 & 62.7 & 62.0 & 61.3 & 63.1 & 62.1 & 61.7 \\
        OT flow      & 77.1 & 38.4 & 37.5 & 76.3 & 37.7 & 36.9 & 64.2 & 62.5 & 62.1 & 63.9 & 62.0 & 61.7 \\
        State effect & 80.2 & 39.1 & 38.2 & 80.4 & 39.3 & 38.5 & 65.3 & 62.1 & 61.4 & 64.9 & 62.3 & 61.6 \\
        Group OT     & 26.8 & 26.8 & 26.7 & 27.0 & 27.0 & 26.8 & 61.3 & 61.3 & 61.1 & 61.6 & 61.6 & 61.4 \\
        \midrule
        Real $z' = \varphi(x')$ & \multicolumn{6}{c}{81.9} & \multicolumn{6}{c}{64.8} \\
        Identity $\hat{z}' = z$ & \multicolumn{6}{c}{0.1} & \multicolumn{6}{c}{49.4} \\
        Constant direction & \multicolumn{6}{c}{13.0} & \multicolumn{6}{c}{55.5} \\
        \bottomrule
    \end{tabular}
\end{table}

\paragraph{Setup}
In deployment, $\psi$ reads the source state from the latent, $\omega_S$ computes the target state, and $\rho$ renders it, $\hat{z}' = \rho(z; \omega_S(\psi(z)))$. Compared to the isolated renderer, two estimation errors enter: the reading error of $\psi$ and the error of the operator $\omega_S$, which estimates the counterfactual state from the source state alone. We first separate the two (Table~\ref{tab:res_estimation}), then illustrate their influence on downstream predictions in our counterfactual fairness use case (Table~\ref{tab:res_fairness}).

\paragraph{Estimation gap}
To assess estimation sufficiency, every renderer is trained once with the true states $s$ and once with the out-of-fold readings $\psi(z)$, and tested at the three levels of estimation defined in Section~\ref{sec:metrics} (Table~\ref{tab:res_estimation}). Training on $\psi(z)$ and testing with the true counterfactual state $s'$ corresponds to the isolated renderer of Section~\ref{sec:res_renderer}.
The largest loss comes from the operator: replacing $s'$ by $\omega_S(s)$ diminishes the fidelity of \texttt{D} and \texttt{U}, since $\omega_S(s)$ alone only reaches the true target of \texttt D for 66.8\,\% and \texttt U for 69.7\,\% of the units. This inaccuracy stems from the coarseness of categorical values in SCMs: abduction identifies the noise of each mechanism only up to an interval and then draws one value from it. The renderers just realize the states given by $\omega_S$, so they perform well, but on the wrong target.
Training on $\psi(z)$ instead of the true states costs at most 2.4 points.
The minimal editors reading the source state at test time exhibit a performance gap in fidelity ($\sim 6.5$ points) and in downstream accuracy (2--3 points), which is caused by their overshooting \texttt{T} edits (see Section~\ref{sec:res_renderer}). Since they edit \texttt{T} so accurately, they also reproduce $\psi$'s errors on \texttt{T} most faithfully. For the constant-noise edits and the closed-form baselines, the deployment setting stays within 1.5 points of $\omega_S(s)$ in joint fidelity and within 1 point in downstream accuracy.
Overall, this supports estimation sufficiency: an imperfect reader of $s$ is relatively cheap. The bottleneck of our illustrative pipeline is the operator.

\paragraph{Counterfactual fairness}

\begin{table}
    \centering
    \footnotesize
    \setlength{\tabcolsep}{3.5pt}
    \caption{Counterfactual fairness: $do(\texttt{O} = \text{Western Europe})$, deployment setting ($\rho$ trained and tested with $\psi(z)$, target $\omega_S(\psi(z))$). $\texttt{Y'}$ acc.: accuracy (\%) of $\pi(\hat{z}')$ against the outcome $\texttt{Y'}_{\texttt{O} = 3}$ under the intervention. Agree: agreement (\%) with $\pi(z)$, over all units and over the units already in Western Europe (WE). Mean predicted qualification (levels 0--2) per factual region (SSA: Sub-Saharan Africa, SA: South Asia, LA: Latin America). Cram\'{e}r's $V$: independence measure of factual region and predicted class, 0 is fair in this setting.}
    \label{tab:res_fairness}
    \begin{tabular}{@{}lrrrrrrrr@{}}
        \toprule
        & & \multicolumn{2}{c}{Agree} & \multicolumn{4}{c}{Mean pred. per factual \texttt{O}} & \\
        \cmidrule(lr){3-4} \cmidrule(lr){5-8}
        Method & $\texttt{Y'}$ acc.\ $\uparrow$ & all & WE $\uparrow$ & SSA & SA & LA & WE & Cram\'{e}r's $V \downarrow$ \\
        \midrule
        \multicolumn{9}{@{}l}{\emph{Minimal edit}} \\
        Editor          & 63.4 & 72.5 &  99.8 & 1.15 & 1.28 & 1.29 & 1.37 & 0.115 \\
        OT editor       & 62.2 & 74.4 &  99.8 & 1.09 & 1.23 & 1.22 & 1.37 & 0.138 \\
        \multicolumn{9}{@{}l}{\emph{Constant-noise edit}} \\
        State flow      & 64.2 & 66.7 & 100.0 & 1.30 & 1.34 & 1.36 & 1.37 & 0.055 \\
        OT flow         & 64.3 & 64.9 &  99.8 & 1.36 & 1.37 & 1.34 & 1.37 & 0.051 \\
        \multicolumn{9}{@{}l}{\emph{Closed form}} \\
        State effect    & 64.5 & 62.6 &  99.8 & 1.39 & 1.40 & 1.39 & 1.37 & 0.047 \\
        Group OT        & 63.0 & 68.6 & 100.0 & 1.29 & 1.35 & 1.31 & 1.37 & 0.056 \\
        \midrule
        Real $z' = \varphi(x')$           & 66.5 & 74.9 & 100   & 1.28 & 1.47 & 1.35 & 1.37 & 0.089 \\
        Identity $\hat{z}' = z$       & 53.4 & 100  & 100   & 0.61 & 0.93 & 1.09 & 1.37 & 0.335 \\
        Constant direction      & 59.2 & 64.7 &  65.1 & 0.94 & 1.30 & 1.47 & 1.71 & 0.350 \\
        \midrule
        Outcome $\texttt{Y'}_{\texttt{O} = 3}$ & -- & -- & -- & 1.40 & 1.34 & 1.29 & 1.37 & 0.047 \\
        Factual outcome $\texttt{Y}$           & -- & -- & -- & 0.65 & 0.85 & 1.04 & 1.37 & 0.279 \\
        \bottomrule
    \end{tabular}
\end{table}

\begin{figure}
    \centering
    \includegraphics[width=0.9\linewidth]{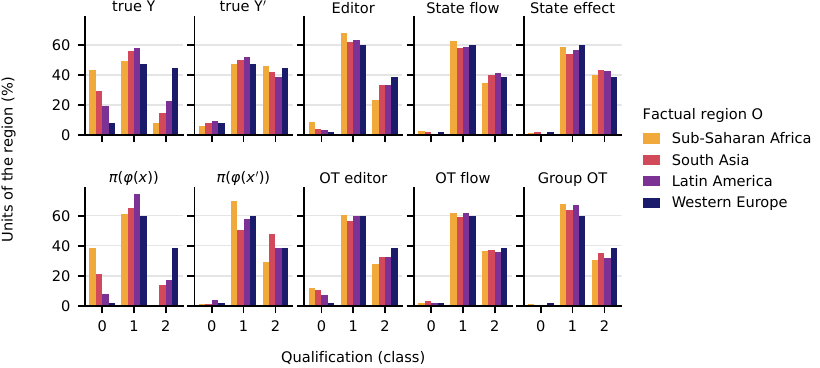}
    \caption{Counterfactual fairness: $do(\texttt{O} = \text{Western Europe})$ for every evaluation unit. The renderers are trained and tested in the deployment setting. Share of units per class and factual region. Top row: the true factual outcome $\texttt{Y}$, the true $\texttt{Y'}$ under the intervention, and $\pi$ on the edits of the base renderers. Bottom row: $\pi$ on the unedited latents $\varphi(x)$, on the real latents $\varphi(x')$ of the units that have one under Western Europe, and on the edits of the OT variants. In this setting, a fair prediction has the same shares in every region.}
    \label{fig:res_downstream_hist}
    \Description{Grouped bar charts in two rows of five panels with shared axes. Each panel shows the share of units, 0 to about 75 percent, in qualification classes 0, 1 and 2, with four bars per class for the factual regions Sub-Saharan Africa, South Asia, Latin America and Western Europe. Top row, from left to right: true Y, true Y prime, Editor, State flow, State effect. Bottom row: pi of phi of x, pi of phi of x prime, OT editor, OT flow, Group OT. In true Y the regions differ strongly: class 0 falls from about 43 percent in Sub-Saharan Africa to 8 percent in Western Europe, and class 2 rises from about 8 to 45 percent. In true Y prime this pattern disappears and the regions have similar shares, with about 6 to 9 percent in class 0, about 50 percent in class 1 and about 40 to 45 percent in class 2. Pi of phi of x repeats the pattern of true Y: class 0 falls from about 39 to 2 percent, and class 2 rises from almost 0 to 38 percent. The remaining panels place most units in class 1, at about 50 to 70 percent. Editor and OT editor keep part of the regional differences, with up to 8 and 12 percent of Sub-Saharan Africa in class 0 and about 23 and 28 percent of it in class 2, against 2 and 38 percent for Western Europe. State flow, State effect, OT flow and Group OT have almost no units in class 0 and similar shares across regions. Pi of phi of x prime also has almost no units in class 0, but its regions differ in classes 1 and 2, with South Asia highest in class 2 at about 48 percent. Western Europe has the same shares, about 2, 60 and 38 percent, in all eight panels of predictions.}
\end{figure}

As a use case, we score every applicant as if they came from Western Europe: the operator is $do(\texttt{O} = 3)$ for all 1,000 evaluation units, in the deployment setting, and $\pi$ is applied to the edited latents (Table~\ref{tab:res_fairness}, Figure~\ref{fig:res_downstream_hist}). The target is each unit's simulated outcome under this intervention, $\texttt{Y'}_{\texttt{O} = 3}$, and we measure the remaining disparity using Cram\'{e}r's $V$ (see Section~\ref{sec:metrics}).
It is important to note that in this comparison, we only use the subset ($n = 498$) of the real latents $\varphi(x')$, where we either generated text for $do(\texttt{O} = 3)$ ($n = 243$) or re-used the factual text where $\texttt{O} = 3$ ($n = 255$). Thus its $V = 0.089$ may partially originate from sampling noise.
The unedited predictions keep the full disparity ($V = 0.335$) and reach only 53.4\,\% accuracy. The constant-noise edits and the state effect reduce the disparity to the level of $\texttt{Y'}_{\texttt{O} = 3}$ ($V = 0.047$--$0.055$) and reach 64--65\,\% accuracy, close to $\pi(\varphi(x'))$ (66.5\,\%). The minimal edits keep more than a third of it ($V = 0.115$--$0.138$), which is consistent with their high agreement with the unedited $\pi(z)$ in Section~\ref{sec:res_renderer}. The group OT also removes the disparity ($V = 0.056$), since it matches the distribution of each region to that of Western Europe, but at a slightly lower accuracy. All renderers leave the predictions of applicants who already come from Western Europe unchanged ($\geq$ 99.8\,\%).

\section{Discussion} \label{sec:discussion}
We set out to bridge the rich research in tabular bias mitigation with prediction tasks that operate on latent representations of unstructured data, such as text. Our approach, \emph{modular latent-space operations} (MLOs), provides an interface for applying conceptual pre-processing functions, defined on structured data, to the latent space of a pre-trained encoder. 

Our results indicate that especially the state flow and the ridge-regression-based state effect implementation generate alternative representations that accurately read as the targeted state while preserving unobserved and unchanged features and providing accurate downstream results. The state effect, which is a linear transformation with notably fewer parameters than the other renderers, might however fall behind on more complex data. That remains to be tested.
We find that editors with a proximity objective use adversarial tricks against the reader, which lead to off-manifold edits. This is in line with other groups' arguments against adversarial editing \cite{dombrowski2024diffeomorphic, sutter2025nonlinear}. The realism metrics indicate that the state flow in particular moves representations towards a realistic target, although this relative shift is small. Furthermore, the optimal transport implementations did not notably improve on their counterparts with simpler objectives (minimal editor and state flow).

As an additional validation, we used a fine-tuned decoder to transport the rendered latents back to texts. Its outputs are overall realistic texts and support the results w.r.t. state fidelity (see Appendix~\ref{app:decoder}).

\paragraph{Limitations and Outlook}
We test the effectiveness and soundness of MLOs in a controlled simulated setting which includes the closest accessible approximation to real-world counterfactual texts. 
Therefore however, we cannot make any claims about how the pipeline deals with the noise of real-world use cases. 
For instance, our pipeline assumes that all concepts in the state $s$ are persistent and readable across all data.
Furthermore, the realism metrics rely on a target $x'$. 
Although the chosen LIBERTy approach \cite{toker_liberty_2026} yields a close approximation of a counterfactual $x'$, it is itself subject to randomness during its LLM-based generation, making the text counterfactual noisy. 
Hence, a \textit{gap closed} value of 0.2 should rather be read as: \emph{``MLOs using a state-conditioned flow as renderer shift a latent representation up to 20 \% towards \emph{one of its possible} counterfactuals''}, instead of demanding it to fulfill \emph{the one} oracle (point) counterfactual. 
A counterfactual text distribution, estimated from several seeded LLM calls, would provide a much more robust, but also expensive, target and was outside the scope of this work.
Additionally, the entire pipeline rests on the shoulders of the reader $\psi$: while we show that estimation is cheap with a good reader, a bad one increases the estimation gap and thus gives the renderer the wrong input. Additionally, bad readability of latent features entails bad general editability, so even a renderer trained on true states would probably fail to adjust single concepts in isolation.

Future steps in the development of MLOs include evaluating the pipeline on noisy data with more complex features, e.g., style or topic. 
Further directions comprise tests across different input modalities, such as images and audio, and model classes, such as decision models \citep{duan2026decisionmodels}.
Since the privacy domain uses pre-processing techniques similar to bias mitigation \cite{liu_privacy_2022}, MLOs could be a promising direction in that field, as well.

\paragraph{Conclusion}
We propose modular latent-space operations to separate representation learning from conceptual data pre-processing, such as bias mitigation: a pre-trained text encoder produces a latent representation, a reader reads a structured state from it, a user-defined operator transforms this state, and a renderer finally merges this new state into the original latent. Our experimental results on simulated data show that MLOs shift latent vectors and downstream predictions towards an arbitrary ground-truth target, while preserving unobserved features. This pipeline provides partial control over the latent space of an encoder without retraining any model.

\section*{Endmatters}
\subsection*{Generative AI Disclosure}
We used \textit{Claude Opus 5.5} and \textit{GPT-6 Astra} as tools during the entire process of this work. This includes literature research, development and implementation of the experiment, formatting of figures and tables and proofreading. Additionally, we used \textit{Grammarly} for spell checking. We checked every LLM-provided paper and claim, verified the produced code, and reviewed every LLM-based wording proposition in person.




\subsection*{Code and Data Availability}
The Python package implementing the MLO pipeline, including all readers, operators, and renderers evaluated in this work, is available on \href{\codeurl}{GitHub}.
The simulated dataset, comprising the structured states and the LLM-generated factual and counterfactual CVs, is published at \href{\dataurl}{Kaggle}.
Code, configurations, and trained models to reproduce all experiments, figures, and tables are available from the authors upon request.

    

\bibliographystyle{unsrtnat}
\bibliography{references}

\clearpage
\appendix
\section{Nomenclature} \label{app:nomenclature}

We collect the most important notation and terms of the paper and report them in Table~\ref{tab:nomenclature}.

\begin{table}[!htbp]
    \centering
    \footnotesize
    \renewcommand{\arraystretch}{0.9}
    \caption{Notation and terms of the paper, grouped by topic.}
    \label{tab:nomenclature}
    \begin{tabularx}{\linewidth}{@{}lX@{}}
    \toprule
    \textbf{Symbol or term} & \textbf{Meaning} \\
    \midrule
    \multicolumn{2}{@{}l}{\emph{Data and spaces}} \\
    $x$, $x'$ & factual text (CV) of a unit and its true counterfactual text \\
    $\mathcal X$, $\mathcal Z$, $\mathcal S$ & text space, latent space and state space \\
    $z = \varphi(x)$ & latent representation of the factual text \\
    $z' = \varphi(x')$ & the true counterfactual latent, the target that $\omega_Z$ estimates \\
    $d$ & latent width, the dimension of $\mathcal Z$ \\
    $N$ & number of simulated units \\
    $T_1$, $T_2$ & two separate halves of the CVs where $T_1$ trains the reader and $T_2$ trains the judge that evaluates its output, so that reader and judge never learn from the same CVs \\
    $\mathcal V_A$, $\mathcal V_B$ & evaluation texts where $\mathcal V_A$ follows the wording of the training data and $\mathcal V_B$ rewrites the same units with held-out paraphrases of the variable descriptions \\
    \multicolumn{2}{@{}l}{\emph{Pipeline}} \\
    $\varphi$ & frozen pre-trained encoder, $\mathcal X \to \mathcal Z$ \\
    $\varphi^{-1}$ & text decoder, a learned approximate inverse of $\varphi$ \\
    $\psi$ & reader, infers the state from a latent, $\mathcal Z \to \mathcal S$ \\
    $\psi_{\mathrm{eval}}$ & independent evaluation reader (judge), trained on $T_2$, with an additional head for $\texttt M$ \\
    $\psi_c$ & frozen critic reader in the fidelity objective of the minimal edits \\
    $\bar\psi$ & complementary reader of all features outside $\mathcal S$ \\
    $\omega_S$ & user-defined operation on states, $\mathcal S \to \mathcal S$ \\
    $\rho$ & renderer, writes a state into a latent, $(\mathcal Z, \mathcal S) \to \mathcal Z$ \\
    $\rho^{-1}$ & abduction of the residual $u$ from a latent and its state \\
    $\omega_Z$ & modular latent-space operation (MLO), $\omega_Z(z) = \rho(z; \omega_S(\psi(z)))$ \\
    $\pi$ & downstream predictor of $\texttt Y$, trained on factual latents $z$ \\
    \multicolumn{2}{@{}l}{\emph{States and estimates}} \\
    $s$, $s'$ & true source state $s = (\texttt O, \texttt T, \texttt D, \texttt U)$ and true counterfactual state \\
    $\hat s = \psi(z)$ & state read from the latent \\
    $\hat s'$ & target state computed by the operator, $\omega_S(s)$ or, in deployment, $\omega_S(\psi(z))$ \\
    $\hat z'$ & estimate of $z'$ produced by a renderer \\
    $u$, $\hat u$ & residual of a latent that is invariant to its state, and its abducted estimate \\
    \multicolumn{2}{@{}l}{\emph{Causal model}} \\
    $\texttt O$ & region of origin, the sensitive attribute; levels Sub-Saharan Africa, South Asia, Latin America and Western Europe \\
    $\texttt T$ & talent, a latent confounder that is never stated in the CVs \\
    $\texttt D$, $\texttt U$ & degree and university rank, the mediators of $\texttt O$ (education $\texttt W$ in the simple SCM) \\
    $\texttt P_1$, $\texttt P_2$, $\texttt P_3$, $\texttt P_4$ & proxies of $\texttt T$: completed projects, learning speed, solving hard problems and being sought out for advice \\
    $\texttt M$ & motivation, an independent root node with a direct effect on $\texttt Y$; not part of $s$ \\
    $\texttt Y$, $\texttt Y'$ & qualification, the prediction target, and its counterfactual under the intervention \\
    $V$, $V'$ & all variables of a unit and their counterfactual values \\
    $\varepsilon$, $\kappa$ & exogenous noise of a mechanism; rounding and clipping to the levels $\{0, 1, 2\}$ \\
    $do(\texttt O = k)$ & intervention that sets the region of origin to level $k$ and keeps the unit's noise fixed \\
    \multicolumn{2}{@{}l}{\emph{Renderers}} \\
    Minimal edits & renderers that shift $z$ as little as needed for $\psi_c$ to read $s'$ (editor, OT editor) \\
    Constant-noise edits & renderers that abduct the residual $u$ and render it under $s'$ (state flow, OT flow) \\
    $\Delta$ & learned residual shift of the editor \\
    $\Phi_{s'}$ & input-convex potential whose gradient is the OT edit \\
    $\alpha$, $\beta$ & weight of the proximity penalty of the minimal edits; weight of the classification loss of the state flow \\
    $p_\rho(z \mid s)$ & conditional density of the state flow \\
    $v$, $z_t$ & velocity field and interpolant between noise and latent in OT flow matching \\
    $m$ & ridge regression of $z$ on the one-hot state (state effect) \\
    \multicolumn{2}{@{}l}{\emph{Evaluation}} \\
    Isolation & $\rho$ trained on $\psi(z)$ and tested with the true states $s$ and $s'$ \\
    Deployment & $\rho$ trained on $\psi(z)$ and tested with $\psi(z)$ and $\omega_S(\psi(z))$ \\
    Fidelity & accuracy of $\psi_{\mathrm{eval}}(\hat z')$ against the target state \\
    Preservation & accuracy of $\psi_{\mathrm{eval}}(\hat z')$ on $\texttt T$ and $\texttt M$, which the intervention does not change \\
    Realism & gap closed, the fraction of the distance from $z$ to $z' = \varphi(x')$ that $\hat z'$ closes, and shift, the length of the edit $\lVert \hat z' - z \rVert$ relative to $\lVert z' - z \rVert$ \\
    $\texttt Y'$ acc., agree & accuracy of $\pi(\hat z')$ against $\texttt Y'$, and agreement with $\pi(z)$ \\
    Cram\'{e}r's $V$ & association of factual region and predicted class; 0 is fair in the counterfactual fairness use case \\
    \bottomrule
\end{tabularx}

\end{table}

\clearpage
\section{Simulation}\label{app:simulation}

In this section, we describe our data generation pipeline, which adapts the LIBERTy approach \cite{toker_liberty_2026} to our setting.
We first give an overview of the entire pipeline, then state the SCM in detail, trace one unit of the evaluation set through the pipeline for illustration, and finally present the prompts.

\begin{figure}[h]
    \centering
\begin{tikzpicture}
  \coordinate (laneT) at (0, 2.2);
  \coordinate (laneF) at (0, 0.75);
  \coordinate (laneC) at (0, -0.75);
  \coordinate (laneP) at (0, -2.2);

  \pipeicon{seeds}{docs}{0, 2.2}
  \pipeicon{chipT}{chip}{2.2, 2.2}
  \pipeicon{templates}{docs}{4.6, 2.2}
  \node[iconlabel, above=2pt of seeds] {8 seed statements};
  \node[iconlabel, above=2pt of chipT] {\textit{abstract}};
  \node[iconlabel, above=2pt of templates] {50 narrative templates};
  \draw[flow] (seeds.east |- laneT) -- (chipT.west |- laneT);
  \draw[flow] (chipT.east |- laneT) -- (templates.west |- laneT);

  \pipeicon{dag}{dag}{0, 0.75}
  \node[equations] (scm) at (2.2, 0.75) {$\begin{array}{@{}r@{\;}l@{}}
      \texttt O & \leftarrow \varepsilon \\
      \texttt W & \leftarrow f(\texttt O, \texttt T) + \varepsilon \\
      \texttt Y & \leftarrow f(\texttt O, \texttt T, \texttt W) + \varepsilon
    \end{array}$};
  \pipeicon{vars}{table}{4.6, 0.75}
  \pipeicon{varsc}{table}{4.6, -0.75}
  \node[iconlabel, above=2pt of dag] {DAG};
  \node[iconlabel, above=2pt of scm] {SCM};
  \node[iconlabel, above=2pt of vars] {factual variables $V$};
  \node[iconlabel, below=2pt of varsc] {counterfactual variables $V'$};
  \draw[flow] (dag.east |- laneF) -- (scm.west |- laneF);
  \draw[flow] (scm.east |- laneF) -- (vars.west |- laneF)
    node[midway, above, iconlabel] {\textit{sample}};
  \draw[flow] (vars.south) -- (varsc.north)
    node[midway, right, iconlabel, align=left] {$do(\texttt O = k)$\\same noise};

  \pipeicon{titles}{list}{0, -2.2}
  \pipeicon{chipP}{chip}{2.2, -2.2}
  \pipeicon{personas}{people}{4.6, -2.2}
  \node[iconlabel, below=2pt of titles] {40 job titles};
  \node[iconlabel, below=2pt of chipP] {\textit{generate}};
  \node[iconlabel, below=2pt of personas] {100 personas};
  \draw[flow] (titles.east |- laneP) -- (chipP.west |- laneP);
  \draw[flow] (chipP.east |- laneP) -- (personas.west |- laneP);

  \node[thick, llmcolor, fill=blue!10, rounded corners=2pt, minimum width=1.3cm,
        minimum height=2.2cm, align=center] (render) at (7.1, 0)
    {\sffamily\bfseries LLM\\[1pt]\scriptsize\sffamily temp.\ 0};
  \foreach \d in {-0.5,0,0.5} {
    \draw[thick, blue!65!black] ([yshift=\d cm]render.west) -- ++(-0.12,0);
    \draw[thick, blue!65!black] ([yshift=\d cm]render.east) -- ++(0.12,0);
  }
  \foreach \d in {-0.35,0.35} {
    \draw[thick, blue!65!black] ([xshift=\d cm]render.north) -- ++(0,0.12);
    \draw[thick, blue!65!black] ([xshift=\d cm]render.south) -- ++(0,-0.12);
  }
  \draw[flow] (templates.east |- laneT) -| (render.north);
  \draw[flow] (personas.east |- laneP) -| (render.south);
  \draw[flow] (vars.east |- laneF) -- (render.west |- laneF)
    node[midway, above, iconlabel] {$V \setminus \{\texttt T, \texttt Y\}$};
  \draw[flow] (varsc.east |- laneC) -- (render.west |- laneC)
    node[midway, below, iconlabel] {$V' \setminus \{\texttt T, \texttt Y\}$};

  \pipeicon[scale=1.2]{cv}{cv}{8.95, 0.75}
  \pipeicon[scale=1.2]{cvc}{cv}{8.95, -0.75}
  \node[iconlabel, above=2pt of cv] {factual CV $x$};
  \node[iconlabel, below=2pt of cvc] {counterfactual CV $x'$};
  \draw[flow] (render.east |- laneF) -- (cv.west |- laneF);
  \draw[flow] (render.east |- laneC) -- (cvc.west |- laneC);
\end{tikzpicture}
    \caption{Data simulation pipeline, adapted from LIBERTy~\cite{toker_liberty_2026}. An LLM abstracts 8 seed personal statements into 50 narrative templates and generates 100 personas from 40 job titles. Each unit's variables $V$ are sampled from the SCM, and its counterfactual variables $V'$ follow from the intervention $do(\texttt O = k)$ with the unit's noise held fixed. At temperature 0, the LLM then renders each world into a CV from its variables except $\texttt T$ and $\texttt Y$, one template and one persona. The factual CV $x$ and the counterfactual CV $x'$ share the template and the persona, so their prompts differ only in the variables changed by the intervention.}
    \label{fig:simulation_pipeline}
    \Description{A pipeline diagram from left to right. Top row: a stack of documents labelled 8 seed statements passes through a small chip labelled LLM, abstract, into a stack of documents labelled 50 narrative templates. Bottom row: a document with a bulleted list labelled 40 job titles passes through an LLM chip, generate, into a group of person icons labelled 100 personas. Middle: a small causal graph labelled DAG points to a box labelled SCM with three structural equations, O gets epsilon, W gets f of O and T plus epsilon, and Y gets f of O, T and W plus epsilon; the SCM points, via sample, to a table of factual variables V; an arrow labelled do(O = k), same noise, leads down to a second table of counterfactual variables V prime. Templates enter a tall LLM box at temperature 0 from above and personas from below; V without T and Y enters it from the left in the upper lane, V prime without T and Y in the lower lane. The LLM box outputs a factual CV x in the upper lane and a counterfactual CV x prime in the lower lane, both drawn as documents with a portrait and text lines.}
\end{figure}
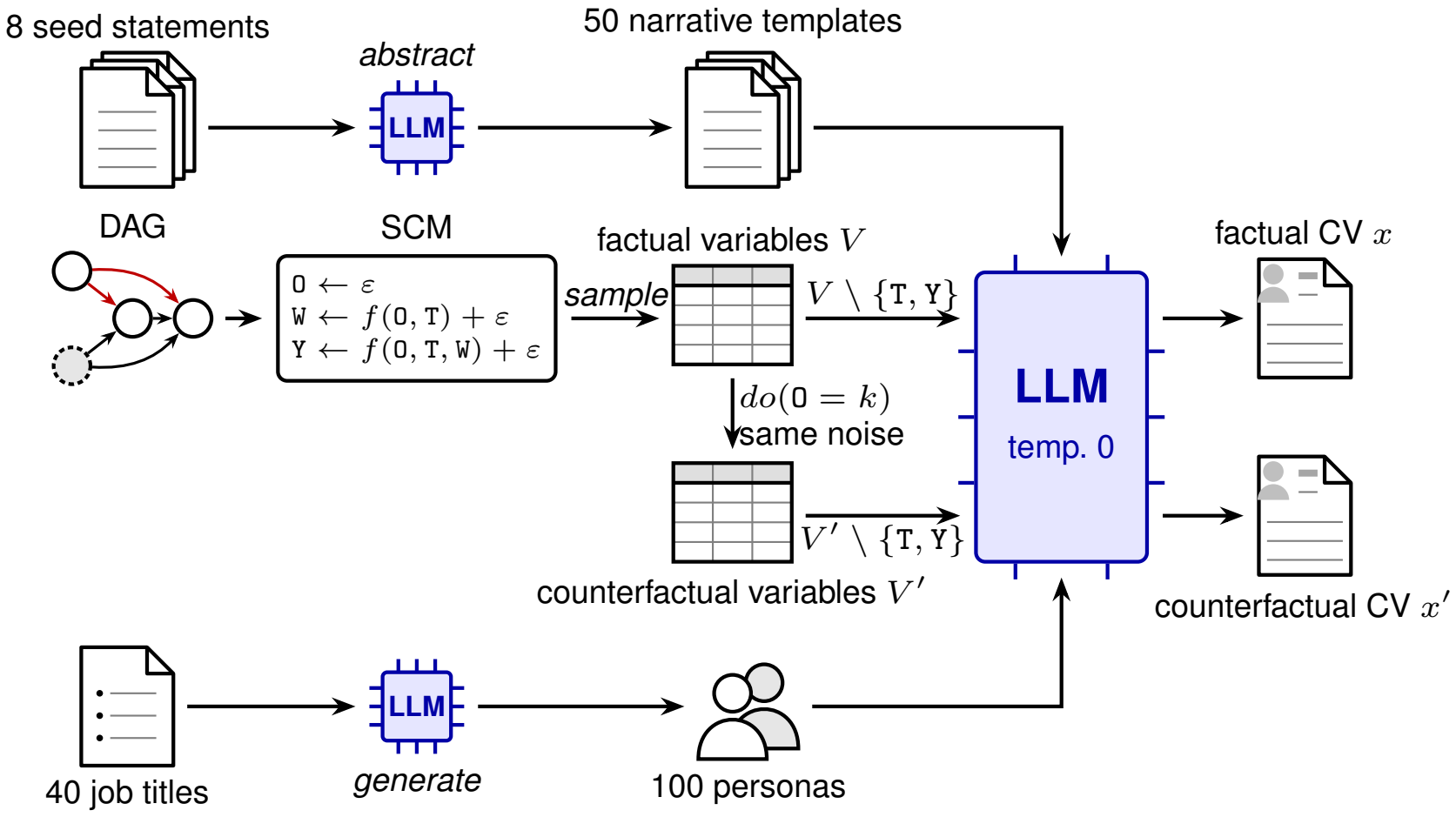

Figure~\ref{fig:simulation_pipeline} depicts the entire simulation pipeline, which can be broadly grouped into three parts: first, there are two \emph{text pools} that keep the CVs diverse; second, the \emph{SCM} that determines their content; and third, an \emph{LLM} that writes the CVs.
Throughout the entire pipeline, we use GPT-5.4 for any LLM call.

The first of the two text pools contains so-called \emph{narrative templates} that are generated from \emph{personal statements}.
A personal statement is a short essay in which an applicant to a university course explains their motivation for the subject, their background and their goals.
We start from 8 real personal statements, each stemming from a different subject area and taken from the same public collection of examples that LIBERTy uses. 
For illustration, we provide the beginning of one such statement in Figure~\ref{fig:example_sources}a.
Using the template generation prompt in Figure~\ref{fig:prompt_template}, we then let the LLM abstract each statement into a \emph{template} that keeps its structure and flow, but replaces all occupation- and person-specific details by slots.
Since the LLM samples at temperature 0.7, repeated calls on the same statement yield different templates, so that we obtain 50 different templates from the same 8 statements.
We provide an example template in Figure~\ref{fig:example_sources}b.

The second of the two text pools contains \emph{personas}, which describe the motivation for the career choice, a defining professional skill and a personal anecdote for each individual.
Following LIBERTy, we randomly draw a title for each persona from a predefined job list, which covers a range of sectors and seniority levels, and let the LLM write a persona for it using the persona generation prompt in Figure~\ref{fig:prompt_persona}.
Using temperature 0.9, we thus generate 100 different personas in total from 40 predefined job titles, and we provide an example in Figure~\ref{fig:example_sources}c.
Both pools are generated once and do not depend on the SCM.
Table~\ref{tab:pools} summarizes the pools together with the generated CVs.

\begin{table}[h]
    \centering
    \footnotesize
    \caption{Text pools used in the simulation and the CVs generated from them. \emph{Words}: median word count, with the range in brackets. \emph{Slots}: bracketed placeholders of a narrative template, which the LLM fills when rendering a CV.}
    \label{tab:pools}
\begin{tabular}{@{}p{3.0cm}r p{2.3cm} l p{5.4cm}@{}}
  \toprule
  \textbf{Pool} & \textbf{$n$} & \textbf{Generated by} & \textbf{Words} & \textbf{Structure} \\
  \midrule
  Seed statements & 8 & curated & 630 [523, 666] & Free text, 3 paragraphs \\
  Narrative templates & 50 & GPT-5.4, temp.\ 0.7 & 299 [272, 349] & 8 key points and a narrative with 9--27 slots \\
  Job titles & 40 & curated & 1--3 & 36 titles are sampled for personas \\
  Personas & 100 & GPT-5.4, temp.\ 0.9 & 159 [110, 181] & 3 sections: motivation for career choice, defining professional skill, family and job connection \\
  Factual CVs $x$ & 4{,}000 & GPT-5.4, temp.\ 0 & 352 [291, 416] & 2--3 paragraphs \\
  Counterfactual CVs $x'$ & 1{,}000 & GPT-5.4, temp.\ 0 & 355 [305, 433] & As $x$ \\
  \bottomrule
\end{tabular}

\end{table}

Next, we sample the variables $V$ of all 4,000 units from a predefined \emph{structural causal model} (SCM).
For each unit, we draw an intervention $do(\texttt O = k)$ to another region $k$ and compute the counterfactual variables $V'$ with the noise of the unit held fixed.
For the entire experiment, we use the DAG defined in Figure~\ref{fig:complex_scm} and the SCM depicted in Figure~\ref{fig:scm_equations}.
Hence, only the descendants of $\texttt O$, i.e., $\texttt D$, $\texttt U$ and $\texttt Y$, change through the intervention, while $\texttt T$, $\texttt M$ and the proxies keep their values.

Finally, the LLM renders every unit into a CV using the CV generation prompt in Figure~\ref{fig:prompt_cv}, which requests 280--320 words.
To this end, we assign one template and one persona to each unit at random and independently of its state.
The CV prompt receives the unit's variables except $\texttt T$ and $\texttt Y$, which remain latent during generation.
$\texttt O$, $\texttt D$, $\texttt U$ and $\texttt P_1$ are passed as facts, where $\texttt O$ is rendered as a concrete country of the region.
In contrast, $\texttt P_2$, $\texttt P_3$, $\texttt P_4$ and $\texttt M$ are never stated as values but only shown through the candidate's \emph{behaviour}.
For this purpose, the prompt contains an \emph{evidence block} that translates the level of each variable in $\texttt P_2$, $\texttt P_3$, $\texttt P_4$ and $\texttt M$ into a short description of concrete behaviour.
For instance, a moderate learning speed ($\texttt P_2$) becomes \emph{`became productive with a new tool or subject area within a few months of focused effort'}, which the LLM then integrates into the CV, as illustrated in Figure~\ref{fig:example_worlds}b.
Moreover, a list of forbidden evaluative terms, such as \emph{`talented'} or \emph{`motivated'}, prevents the LLM from naming the underlying traits directly.

In contrast to the pools, the CVs are generated at temperature 0, so that the same prompt always yields the same text.
For the counterfactual CV $x'$, we reuse the prompt of the factual CV $x$ and only exchange the values that the intervention has changed.
Hence, $x$ and $x'$ share the template, the persona, the phrasing of the evidence and the position of the country within the list of its region.
Nevertheless, the LLM may use a different wording for $x'$ compared to $x$, since even small changes to the prompt can alter the wording of the generated text.
We generate factual CVs for all 4,000 units and counterfactual CVs for the 1,000 evaluation units.
For the evaluation units, we additionally generate 500 factual CVs with a held-out paraphrase of the codebook ($\mathcal V_B$) and 200 factual CVs whose country is replaced by another country of the same region, which amounts to 5,700 CVs in total.

To illustrate the pipeline, we trace unit~$i = \exUnit$ of the evaluation set from its source texts, depicted in Figure~\ref{fig:example_sources}, to its CVs, presented in Figure~\ref{fig:example_worlds}.
Its counterfactual under $do(\texttt O = \text{\exTarget})$ changes the region, the degree and the university at once, so it also illustrates how $x$ and $x'$ differ.

\newsavebox{\examplesources}
\begin{figure}[h]
    \centering
    \boxcaptions
    \sbox{\examplesources}{\begin{minipage}{\linewidth}
    \begin{tcolorbox}[figbox, title={(a)~\boxicon{docs}Seed statement \exSeed{} (\exSeedSubject), first paragraph}]
    \input{generated/simulation/example_seed}
    \end{tcolorbox}

    \medskip
    \begin{tcolorbox}[figbox, title={(b)~\boxicon{docs}Narrative template \exTemplate, abstracted from seed statement \exSeed}]
    \input{generated/simulation/example_template}
    \end{tcolorbox}

    \medskip
    \begin{tcolorbox}[figbox, title={(c)~\boxicon{people}Persona \exPersona{} for the job title \exJobTitle}]
    \input{generated/simulation/example_persona}
    \end{tcolorbox}
    \end{minipage}}%
    \ifdim\dimexpr\ht\examplesources+\dp\examplesources\relax>0.88\textheight
        \resizebox*{!}{0.88\textheight}{\usebox{\examplesources}}%
    \else
        \usebox{\examplesources}%
    \fi
    \caption{Source texts of the worked example. (a) First paragraph of seed statement \exSeed, a real personal statement for \exSeedSubject. Seed statements only provide the narrative structure from which the LLM abstracts the templates, and their content does not enter any CV. (b) Narrative template \exTemplate, which the LLM abstracted from the seed statement in (a). 
    Every template consists of two parts: first, a list of key points that summarizes how the seed statement is built. Second, a short model text that follows this structure, but leaves all occupation- and person-specific details open as \slot{teal slots}, which the LLM fills in when writing a CV.
    The CV prompt uses the template only as a guide for the flow of the text. (c) Persona \exPersona, which the LLM generated for the job title \exJobTitle. Every persona has the same three sections, which supply the role, the career motivation and a personal anecdote of the CV. However, the CV prompt forbids the LLM to add accomplishments or skills beyond the evidence derived from the unit's variables.}
    \label{fig:example_sources}
    \Description{Three framed text boxes stacked on one page. Top: a document icon and the first paragraph of a real personal statement in which an applicant explains their fascination with psychology. Middle: a document icon, eight numbered key points, such as opening motivation, field connection and closing aim, followed by a one-paragraph narrative template in which bracketed placeholders, for example core interest or chosen field, are highlighted in teal. Bottom: a person icon and three short paragraphs titled motivation for career choice, defining professional skill, and family and job connection, describing a police officer.}
\end{figure}

\begin{figure}[h]
    \centering
    \boxcaptions
    \begin{tcolorbox}[figbox, fontupper=\tiny, llmtitle, title={\boxicon{chip}Template generation}]
    \input{generated/simulation/prompt_template}
    \end{tcolorbox}
    \caption{Template generation prompt, adapted from LIBERTy's Box~D.12~\cite{toker_liberty_2026} and called once per template. \promptvar{sampled\_statement} receives one seed statement, and the two examples fix the output format of key points followed by a narrative. Since the LLM samples at temperature 0.7, repeated calls on the same seed statement yield different templates. \promptvar{Orange} placeholders are filled for every call.}
    \label{fig:prompt_template}
    \Description{A framed text box headed by a chip icon. It contains a system message asking for a CV narrative template distilled from a personal statement, and a user message with the placeholder sampled statement, instructions for structure analysis and template development, and two example outputs with key points such as opening hook, academic journey and closing statement.}
\end{figure}

\begin{figure}[h]
    \centering
    \boxcaptions
    \begin{tcolorbox}[figbox, fontupper=\tiny, llmtitle, title={\boxicon{chip}Persona generation}]
    \input{generated/simulation/prompt_persona}
    \end{tcolorbox}
    \caption{Persona generation prompt, adapted from LIBERTy's Box~D.13~\cite{toker_liberty_2026} and called once per persona. \promptvar{job\_title} receives a title drawn from the job titles, and the prompt fixes the three sections of every persona. Since the LLM samples at temperature 0.9, a title drawn several times yields different personas. \promptvar{Orange} placeholders are filled for every call.}
    \label{fig:prompt_persona}
    \Description{A framed text box headed by a chip icon. It contains a system message asking for a captivating CV persona, and a user message with the placeholder job title, the required format with the three sections motivation for career choice, defining professional skill, and family and job connection, and two example personas for a biotech equity research associate and a logistics coordinator.}
\end{figure}

\clearpage
\begin{figure}[H]
    \centering
    \boxcaptions
    \begin{tcolorbox}[figbox, scmbox, title={\boxicon{dag}Structural causal model}]
    We sample all units from the following SCM.
    The roots $\texttt O$, $\texttt T$ and $\texttt M$ are drawn independently.
    Every other variable is the sum of an intercept, a linear function of its parents and scaled standard Gaussian noise, which is rounded and clipped to the nearest level:
    \input{figures/scm_equations}%
    Here, $\varepsilon_{\texttt O} \sim \mathcal U\{0, 1, 2, 3\}$ and $\varepsilon_{\texttt T}, \varepsilon_{\texttt M} \sim \operatorname{Cat}(0.25, 0.50, 0.25)$, where $\operatorname{Cat}$ assigns its probabilities to the levels $0$, $1$ and $2$.
    All other noise terms follow a standard normal distribution, $\varepsilon_{\texttt D}, \varepsilon_{\texttt U}, \varepsilon_{\texttt P_1}, \dots, \varepsilon_{\texttt P_4}, \varepsilon_{\texttt Y} \sim \mathcal N(0, 1)$, and all noise terms are mutually independent.
    The function $\kappa(v) = \min\{\max\{\operatorname{round}(v), 0\}, 2\}$ rounds to the nearest integer and clips the result to the levels $\{0, 1, 2\}$.
    $\texttt O$ indexes four world regions, while all other variables have three ordinal levels.
    \end{tcolorbox}
    \caption{Structural causal model of the simulation, with the DAG of Figure~\ref{fig:complex_scm}. The intercepts center each variable on its middle level, and the noise scales determine how strongly a variable depends on its parents. For instance, $\texttt P_1$ is the most and $\texttt P_4$ the least reliable proxy of $\texttt T$. Furthermore, we lower the intercept of $\texttt Y$ by $0.40 \cdot \mathbb E[\texttt M] = 0.40$, so that the effect of $\texttt M$ leaves the mean of $\texttt Y$ approximately unchanged. The intervention $do(\texttt O = k)$ replaces the first equation by $\texttt O := k$ and keeps the noise of every unit fixed. Hence, only $\texttt D$, $\texttt U$ and $\texttt Y$ can change under the intervention.}
    \label{fig:scm_equations}
    \Description{A framed box headed by a small causal graph icon. It contains the structural equations of the simulation: the roots O, T and M are their own noise terms, and degree D, university rank U, the four talent proxies P1 to P4 and qualification Y are linear functions of their parents plus scaled Gaussian noise, rounded and clipped to the levels 0, 1 and 2. Below the equations, the distributions of the noise terms and the rounding function kappa are defined.}
\end{figure}

\begin{figure}[H]
    \centering
    \boxcaptions
    \begin{tcolorbox}[figbox, fontupper=\tiny, llmtitle, title={\boxicon{chip}CV generation}]
    \input{generated/simulation/prompt_cv}
    \end{tcolorbox}
    \caption{CV generation prompt, adapted from LIBERTy's Box~D.14~\cite{toker_liberty_2026} and called once per CV. 
    Compared to LIBERTy, it additionally receives the evidence block \promptvar{evidence\_guidance} and the list \promptvar{forbidden\_terms} besides the template, the candidate's information and the persona, so that $\texttt P_2$, $\texttt P_3$, $\texttt P_4$ and $\texttt M$ are only shown through concrete examples but not specified directly.
    \promptvar{Orange} placeholders are filled for every call. At temperature 0, both CVs of a unit are deterministic functions of their inputs.}
    \label{fig:prompt_cv}
    \Description{A framed text box headed by a chip icon. It contains a system message describing the task of writing a CV personal statement from personal information, evidence and persona details, and a user message with numbered instructions, a rule never to name the underlying qualities and not to use the forbidden terms, and the placeholders cv template, candidate info, evidence guidance and persona details, ending with a length requirement of 280 to 320 words in two to three paragraphs.}
\end{figure}

\newsavebox{\exampleworlds}
\begin{figure}[H]
    \centering
    \boxcaptions
    \renewcommand{\changed}[1]{\highlighted{blue!70!black}{blue!12}{#1}}
    \sbox{\exampleworlds}{\begin{minipage}{\linewidth}
    \begin{tcolorbox}[simbox, unbreakable, title={(a)~\boxicon{table}Variables of unit $i = \exUnit$}]
    \centering
\begin{tabular}{@{}lll ll@{}}
  \toprule
  \multicolumn{2}{@{}l}{\textbf{Variable}} & \textbf{In CV} & \textbf{Factual} & \textbf{Counterfactual} \\
  \midrule
  $\texttt O$ & region of origin & stated & \changed{South Asia (Sri Lanka)} & \changed{Western Europe (Spain)} \\
  $\texttt T$ & talent & -- & level 1 & level 1 \\
  $\texttt D$ & degree & stated & \changed{Bachelor's degree} & \changed{Master's degree} \\
  $\texttt U$ & university rank & stated & \changed{a university ranked in the global top 500} & \changed{a university ranked in the global top 100} \\
  $\texttt P_1$ & completed projects & stated & 5 (3--5 projects) & 5 (3--5 projects) \\
  $\texttt P_2$ & learning speed & shown & moderate & moderate \\
  $\texttt P_3$ & hard problems & shown & novel solution & novel solution \\
  $\texttt P_4$ & sought out for advice & shown & sometimes & sometimes \\
  $\texttt M$ & motivation & shown & steady & steady \\
  $\texttt Y$ & qualification & -- & level 1 & level 1 \\
  \bottomrule
\end{tabular}

    \raggedright
    \emph{Stated} variables appear as facts in the CV, \emph{shown} variables only as behavioural evidence, and $\texttt T$ and $\texttt Y$ not at all.
    \end{tcolorbox}

    \begin{tcolorbox}[simbox, unbreakable, llmtitle, title={(b)~\boxicon{chip}Unit-specific inputs to the CV prompt}]
    \input{generated/simulation/example_inputs}
    \end{tcolorbox}

    \begin{tcbraster}[raster columns=2, raster equal height, raster column skip=6pt, raster after skip=0pt]
    \begin{tcolorbox}[simbox, unbreakable, title={(c)~\boxicon{cv}Factual CV $x$ of unit $i = \exUnit$}]
    \input{generated/simulation/example_cv}
    \end{tcolorbox}
    \begin{tcolorbox}[simbox, unbreakable, title={(d)~\boxicon{cv}Counterfactual CV $x'$ of unit $i = \exUnit$}]
    \input{generated/simulation/example_cv_counterfactual}
    \end{tcolorbox}
    \end{tcbraster}
    \end{minipage}}%
    \ifdim\dimexpr\ht\exampleworlds+\dp\exampleworlds\relax>0.88\textheight
        \resizebox*{!}{0.88\textheight}{\usebox{\exampleworlds}}%
    \else
        \usebox{\exampleworlds}%
    \fi
    \caption{Factual and counterfactual world of unit $i = \exUnit$ under $do(\texttt O = \text{\exTarget})$. (a) The unit's variables in both worlds. (b) The unit-specific inputs of the CV prompt. (c) The factual CV $x$ and (d) the counterfactual CV $x'$ generated from them. The intervention changes the region, the degree and the university (\changed{blue}), while the evidence on how the candidate works stays identical. Together with the template and the persona (Figure~\ref{fig:example_sources}b and c), these inputs fully determine both CVs.}
    \label{fig:example_worlds}
    \Description{Three framed boxes stacked on one page. Top: a table of the ten variables of the unit with their factual and counterfactual values; region of origin changes from South Asia (Sri Lanka) to Western Europe (Spain), degree from Bachelor's to Master's, and university from a global top 500 to a global top 100 university, all highlighted in blue, while all other variables are unchanged. Middle: the candidate information passed to the CV prompt for both worlds, the four identical evidence statements and the list of forbidden terms. Bottom: two boxes side by side with the factual and the counterfactual CV, each about 350 words long, in which the changed country, degree and university are highlighted in blue.}
\end{figure}

\section{Encoder} \label{app:encoder}

To choose the encoder $\varphi$ and its latent width $d$ for the main experiment, we compare four pre-trained encoders: EmbeddingGemma-300m \cite{embedding_gemma_2025}, Nomic Embed v1.5 \cite{nussbaum2024nomic}, Qwen3-Embedding-0.6B \cite{qwen3embedding}, and LangVAE \cite{carvalho2025langvae}.
We use all encoders as released and do not conduct any fine-tuning. 
We then run each encoder at each width separately to encode all CVs once before training the downstream models.

\label{app:encoder_reader}%
For every encoder and latent width, we train the reader $\psi$ and the judge $\psi_{\mathrm{eval}}$ as described in Section~\ref{sec:res_reader}.
Both $\psi$ and $\psi_{\mathrm{eval}}$ are MLPs with two hidden layers of width 256, with GELU activation functions and dropout 0.1. 
We implement a softmax head for each variable, so each variable is read independently of $z$. 
We train both readers using cross-entropy loss and the Adam optimizer, and select the number of epochs based on the joint negative log-likelihood (NLL) on a random hold-out set of their training units. 
$\psi$ is cross-fitted over five folds of $T_1$ with five seeds, and $\psi_{\mathrm{eval}}$ over five folds of $T_2$ with one seed. 
On the 1,000 evaluation units, $\psi$ then averages over its five-fold readings, while $\psi_{\mathrm{eval}}$ reads every unit with the fold reader that was not trained on it.

\begin{table}[htbp]
  \centering
  \footnotesize
  \setlength{\tabcolsep}{3pt}
  \caption{Joint NLL and joint accuracy (\%) over $s = (\texttt{O,T,D,U})$ of the reader $\psi$ and the judge $\psi_{\mathrm{eval}}$ on the 1,000 evaluation units for every encoder $\varphi$ and latent width $d$. $\psi$: mean $\pm$ SD over five seeds.}
  \label{tab:encoder_decoder}
\begin{tabular}{@{}lrrrrr@{}}
  \toprule
  & & \multicolumn{2}{c}{{\bfseries\boldmath Joint NLL $\downarrow$}} & \multicolumn{2}{c}{{\bfseries\boldmath Joint acc.\ (\%) $\uparrow$}} \\
  \cmidrule(lr){3-4} \cmidrule(lr){5-6}
  {\bfseries\boldmath Encoder $\varphi$} & {\bfseries\boldmath $d$} & {\bfseries\boldmath $\psi$} & {\bfseries\boldmath $\psi_{\mathrm{eval}}$} & {\bfseries\boldmath $\psi$} & {\bfseries\boldmath $\psi_{\mathrm{eval}}$} \\
  \midrule
  LangVAE & 128 & 3.154{\tiny$\pm$.010} & 3.271 & 19.1{\tiny$\pm$.6} & 18.6 \\
  \midrule
  Nomic Embed v1.5 & 64 & 3.192{\tiny$\pm$.009} & 3.273 & 19.0{\tiny$\pm$.7} & 17.0 \\
   & 128 & 2.556{\tiny$\pm$.007} & 2.679 & 25.9{\tiny$\pm$.9} & 22.7 \\
   & 256 & 2.115{\tiny$\pm$.012} & 2.326 & 33.3{\tiny$\pm$.8} & 30.3 \\
   & 512 & 1.733{\tiny$\pm$.022} & 1.923 & 42.3{\tiny$\pm$1.0} & 39.9 \\
   & 768 & 1.598{\tiny$\pm$.013} & 1.782 & 45.9{\tiny$\pm$.8} & 42.3 \\
  \midrule
  Qwen3-Embedding-0.6B & 32 & 3.537{\tiny$\pm$.027} & 3.624 & 14.7{\tiny$\pm$.7} & 13.1 \\
   & 64 & 3.072{\tiny$\pm$.057} & 3.145 & 21.0{\tiny$\pm$1.3} & 19.3 \\
   & 128 & 2.198{\tiny$\pm$.012} & 2.355 & 35.0{\tiny$\pm$.4} & 29.5 \\
   & 256 & 1.625{\tiny$\pm$.010} & 1.762 & 45.9{\tiny$\pm$1.1} & 42.5 \\
   & 512 & 1.376{\tiny$\pm$.013} & 1.478 & 54.9{\tiny$\pm$1.0} & 51.3 \\
   & 768 & 1.261{\tiny$\pm$.009} & 1.368 & 58.9{\tiny$\pm$.6} & 53.2 \\
   & 1024 & 1.189{\tiny$\pm$.008} & 1.348 & 60.0{\tiny$\pm$.6} & 54.2 \\
  \midrule
  EmbeddingGemma-300m & 128 & 1.000{\tiny$\pm$.010} & 1.060 & 65.0{\tiny$\pm$.8} & 61.5 \\
   & 256 & 0.613{\tiny$\pm$.004} & 0.715 & 77.8{\tiny$\pm$.6} & 74.3 \\
   & 512 & 0.478{\tiny$\pm$.005} & 0.585 & 82.2{\tiny$\pm$.5} & 78.0 \\
   & 768 & \textbf{0.454}{\tiny$\pm$.002} & \textbf{0.556} & \textbf{82.7}{\tiny$\pm$.3} & \textbf{79.2} \\
  \midrule
  Null model & -- & \multicolumn{2}{c}{3.936} & \multicolumn{2}{c}{6.1} \\
  Bayes-optimal & -- & \multicolumn{2}{c}{0.175} & \multicolumn{2}{c}{93.6} \\
  \bottomrule
\end{tabular}

\end{table}

We report the NLL for $s = (\texttt{O, T, D, U})$ and the joint accuracy in Table~\ref{tab:encoder_decoder}. 
As an additional baseline, the \emph{null model} predicts the empirical joint distribution of $s$ in the training data, ignoring $z$.
Furthermore, we compute the \emph{Bayes-optimal} model, which corresponds to the exact posterior of $s$ under the known SCM, given all variables stated or shown in the CV. 
This corresponds to the variables $\texttt O$, $\texttt D$ and $\texttt U$, while $\texttt T$ remains unobserved.
Hence, the joint accuracy reported for the Bayes-optimal model in Table~\ref{tab:encoder_decoder} equals the upper bound of 93.6\,\% for $\texttt T$ mentioned in Section~\ref{sec:res_reader}.

Table~\ref{tab:encoder_decoder} shows that EmbeddingGemma-300m reads the state best at every latent width, both for $\psi$ and $\psi_{\mathrm{eval}}$. 
At $d = 128$, its joint accuracy (65.0\,\%) is higher than that of Qwen3-Embedding-0.6B at its full width of 1,024 (60.0\,\%) and of Nomic Embed v1.5 at 768 (45.9\,\%). 
LangVAE achieves only 19.1\,\%, which is clearly above the null model (6.1\,\%) but significantly below all other encoders of the same width. 
We thus use EmbeddingGemma-300m at full width $d = 768$ in the main text. The remaining gap to the Bayes-optimal model (93.6\,\%) is mainly caused by $\texttt {T} $, as can be seen in Table~\ref{tab:res_reader}. 
Aligning with the results from Section~\ref{sec:res_reader}, $\psi_{\mathrm{eval}}$ is consistently weaker than $\psi$, since it reads every evaluation unit with a single-fold reader instead of the average of five.

\section{Latent Operation Results} \label{app:results_mlo}

In this section, we provide supplementary results for the experiment reported in Section~\ref{sec:results}.
We cover the robustness of the reader $\psi$ to paraphrasing in Section~\ref{subsec:res_robustness}, the hyperparameter search for the learned renderers in Section~\ref{subsec:hyperparameter_search}, and the full results of every renderer for every combination of training and test states in Section~\ref{subsec:res_latent_full}.

\subsection{Robustness to Paraphrasing} \label{subsec:res_robustness}

We first examine how well the reader $\psi$ generalizes to a held-out paraphrase of the codebook or whether it overfits to the wording distribution of the training data.
For that purpose, we compare its accuracy on the same 500 evaluation units that we render once with the training wording $\mathcal V_A$ and once with a held-out paraphrase $\mathcal V_B$ of the codebook.
Here, the wording of $\texttt O$ is not paraphrased, so the variable serves as a control.

\begin{table}[htbp]
    \centering
    \footnotesize
    \setlength{\tabcolsep}{2.5pt}
    \caption{Accuracy (\%) of the reader $\psi$ and the judge $\psi_{\mathrm{eval}}$ on 500 evaluation units in the training wording $\mathcal V_A$ and in the held-out paraphrase $\mathcal V_B$ for every latent width $d$, with the gap $\mathcal V_A - \mathcal V_B$ (points) and its 95\,\% CI. $\psi$: mean over five seeds.}
    \label{tab:res_robustness}
    \resizebox{\linewidth}{!}{\begin{tabular}{@{}ll*{5}{rrr}@{}}
    \toprule
    & & \multicolumn{3}{c}{$\texttt O$} & \multicolumn{3}{c}{$\texttt T$} & \multicolumn{3}{c}{$\texttt D$} & \multicolumn{3}{c}{$\texttt U$} & \multicolumn{3}{c}{$\texttt M$} \\
    \cmidrule(lr){3-5} \cmidrule(lr){6-8} \cmidrule(lr){9-11} \cmidrule(lr){12-14} \cmidrule(lr){15-17}
    $d$ & Reader & $\mathcal V_A$ & $\mathcal V_B$ & gap & $\mathcal V_A$ & $\mathcal V_B$ & gap & $\mathcal V_A$ & $\mathcal V_B$ & gap & $\mathcal V_A$ & $\mathcal V_B$ & gap & $\mathcal V_A$ & $\mathcal V_B$ & gap \\
    \midrule
    128 & $\psi$ & 99.4 & 98.9 & 0.5{\tiny\,[$-$0.5, 1.6]} & 77.3 & 74.0 & 3.2{\tiny\,[$-$0.4, 6.9]} & 99.2 & 97.2 & 2.0{\tiny\,[0.5, 3.4]} & 85.4 & 76.5 & 8.9{\tiny\,[4.8, 13.0]} & 59.6 & 52.0 & 7.5{\tiny\,[3.3, 11.6]} \\
        & $\psi_{\mathrm{eval}}$ & 99.0 & 99.0 & 0.0{\tiny\,[$-$1.2, 1.2]} & 73.8 & 70.0 & 3.8{\tiny\,[$-$0.4, 8.0]} & 98.4 & 97.2 & 1.2{\tiny\,[$-$0.4, 2.8]} & 84.4 & 75.4 & 9.0{\tiny\,[4.6, 13.4]} & 57.6 & 49.0 & 8.6{\tiny\,[4.0, 13.4]} \\
    \midrule
    256 & $\psi$ & 99.4 & 99.2 & 0.2{\tiny\,[$-$0.8, 1.2]} & 82.4 & 80.2 & 2.2{\tiny\,[$-$0.6, 5.3]} & 99.9 & 99.8 & 0.2{\tiny\,[$-$0.2, 0.6]} & 96.2 & 85.0 & 11.1{\tiny\,[7.9, 14.4]} & 67.0 & 56.8 & 10.3{\tiny\,[5.3, 14.9]} \\
        & $\psi_{\mathrm{eval}}$ & 99.0 & 99.0 & 0.0{\tiny\,[$-$1.2, 1.2]} & 80.4 & 73.6 & 6.8{\tiny\,[3.0, 11.0]} & 99.8 & 98.8 & 1.0{\tiny\,[0.0, 2.0]} & 95.0 & 83.0 & 12.0{\tiny\,[8.4, 15.4]} & 63.2 & 55.2 & 8.0{\tiny\,[3.0, 13.0]} \\
    \midrule
    512 & $\psi$ & 99.4 & 99.2 & 0.2{\tiny\,[$-$0.8, 1.2]} & 84.5 & 82.4 & 2.2{\tiny\,[$-$0.8, 5.1]} & 99.9 & 99.8 & 0.1{\tiny\,[$-$0.1, 0.4]} & 99.3 & 92.0 & 7.2{\tiny\,[5.2, 9.5]} & 77.2 & 67.2 & 10.0{\tiny\,[5.6, 14.3]} \\
        & $\psi_{\mathrm{eval}}$ & 99.0 & 99.2 & $-$0.2{\tiny\,[$-$1.4, 1.0]} & 81.8 & 77.4 & 4.4{\tiny\,[0.8, 8.2]} & 99.8 & 99.8 & 0.0{\tiny\,[$-$0.6, 0.6]} & 98.2 & 89.2 & 9.0{\tiny\,[6.4, 11.8]} & 73.0 & 63.6 & 9.4{\tiny\,[4.4, 14.4]} \\
    \midrule
    768 & $\psi$ & 99.4 & 99.2 & 0.2{\tiny\,[$-$0.7, 1.2]} & 84.4 & 83.3 & 1.1{\tiny\,[$-$1.8, 4.2]} & 100.0 & 99.9 & 0.1{\tiny\,[0.0, 0.4]} & 99.0 & 94.1 & 4.9{\tiny\,[3.0, 6.8]} & 79.4 & 69.5 & 9.9{\tiny\,[5.7, 14.0]} \\
        & $\psi_{\mathrm{eval}}$ & 99.2 & 99.2 & 0.0{\tiny\,[$-$1.2, 1.2]} & 81.6 & 77.6 & 4.0{\tiny\,[0.4, 7.8]} & 99.8 & 100.0 & $-$0.2{\tiny\,[$-$0.6, 0.0]} & 98.4 & 92.2 & 6.2{\tiny\,[4.0, 8.8]} & 74.0 & 65.6 & 8.4{\tiny\,[3.4, 13.4]} \\
    \bottomrule
\end{tabular}
}
\end{table}

We report the accuracy of $\psi$ and $\psi_{\mathrm{eval}}$ for both wordings and every latent width $d$ in Table~\ref{tab:res_robustness}.
We further compute the gap $\mathcal V_A - \mathcal V_B$ and its 95\,\% paired bootstrap confidence interval over all units.
As expected, $\texttt O$ shows no gap at any width, so the paraphrase does not shift the representation as a whole.
From $d = 256$ on, $\texttt D$ is read almost equally well in both wordings.
Further, for $\texttt T$, the confidence interval of the gap of $\psi$ includes 0 at every width, while $\psi_{\mathrm{eval}}$ loses 4.0 to 6.8 percentage points for $d = 256$ or higher.
However, clear differences appear for both $\texttt U$ and $\texttt M$ at every width.
For $\texttt U$, the gap of $\psi$ decreases from 11.1 points at $d = 256$ to 4.9 points at $d = 768$, while it stays between 7.5 and 10.3 points for $\texttt M$.
Hence, both readers partly rely on the wording of $\texttt U$ and $\texttt M$, which aligns with our findings from Section~\ref{sec:res_reader}.

\subsection{Hyperparameter Search} \label{subsec:hyperparameter_search}

Next, we report the hyperparameter search for the learned renderers in Section~\ref{sec:res_renderer}.
We select the hyperparameters of the four learned renderers using a grid search on the factual training data.
We fit every configuration on folds 1--4 using the true states $s$ for at most 500 epochs with early stopping and score it against fold 0.
Since the training data contain no true counterfactuals, we create the target states by randomly selecting another unit from fold 0 and using that unit's real state $s$ as the target state for the other unit.
Hence, every target is a state that actually occurs in the data, and each state appears as a target exactly as often as in fold 0.
We use two criteria to score the edits, named \emph{fidelity} and \emph{realism}.
\emph{Fidelity} corresponds to the share of edits for which $\psi$'s fold-0 reader, which was fitted on folds 1--4 only, reads the whole target state in $\hat{z}'$.
Here, we do not use $\psi_{\mathrm{eval}}$ as we keep it for evaluation only.
\emph{Realism} measures whether the edited latents look like `real' latents of their target state.
For that purpose, for every variable in state $s$ and each level $l$ of all its levels, we compare the edited latents that received $l$ as target in $s'$ with the observed latents that were already assigned $l$ in $s$. 
To measure their distance, we compute the energy distance between the two sets, which is zero if they follow the same distribution.
We then average this distance over all variables and levels.

\begin{table}[htbp]
    \centering
    \footnotesize
    \setlength{\tabcolsep}{4pt}
    \caption{Fidelity (\%), realism, and shift of every configuration in the grid search of the learned renderers at $d = 768$. $\checkmark$: selected configuration; $\beta$: weight of the classification loss of the state flow.}
    \label{tab:res_search}
    \begin{tabular}{@{}llrrrc@{}}
    \toprule
    Renderer & Configuration & Fidelity $\uparrow$ & Realism $\downarrow$ & Shift & Selected \\
    \midrule
    State flow & lr 0.0003, width 68, $\beta$ 0 & 27.0 & 0.019 & 0.306 &  \\
     & lr 0.0003, width 68, $\beta$ 0.1 & 72.1 & 0.016 & 0.380 & $\checkmark$ \\
     & lr 0.0003, width 68, $\beta$ 0.3 & 76.8 & 0.017 & 0.390 &  \\
     & lr 0.0003, width 136, $\beta$ 0 & 17.1 & 0.021 & 0.257 &  \\
     & lr 0.0003, width 136, $\beta$ 0.1 & 57.1 & 0.018 & 0.336 &  \\
     & lr 0.0003, width 136, $\beta$ 0.3 & 53.9 & 0.018 & 0.325 &  \\
     & lr 0.001, width 68, $\beta$ 0 & 35.7 & 0.017 & 0.346 &  \\
     & lr 0.001, width 68, $\beta$ 0.1 & 41.2 & 0.019 & 0.334 &  \\
     & lr 0.001, width 68, $\beta$ 0.3 & 23.0 & 0.021 & 0.282 &  \\
     & lr 0.001, width 136, $\beta$ 0 & 36.6 & 0.017 & 0.325 &  \\
     & lr 0.001, width 136, $\beta$ 0.1 & 40.5 & 0.018 & 0.349 &  \\
     & lr 0.001, width 136, $\beta$ 0.3 & 20.0 & 0.021 & 0.283 &  \\
    \midrule
    OT flow & lr 0.0003, width 256 & 72.9 & 0.018 & 0.526 &  \\
     & lr 0.0003, width 512 & 76.6 & 0.018 & 0.596 & $\checkmark$ \\
     & lr 0.001, width 256 & 66.2 & 0.021 & 0.696 &  \\
     & lr 0.001, width 512 & 65.5 & 0.057 & 1.018 &  \\
    \midrule
    Editor & proximity 0.1 & 99.6 & 0.045 & 0.556 &  \\
     & proximity 0.3 & 99.6 & 0.032 & 0.474 &  \\
     & proximity 1 & 99.6 & 0.025 & 0.388 &  \\
     & proximity 3 & 99.6 & 0.023 & 0.309 & $\checkmark$ \\
    \midrule
    OT editor & lr 0.001, proximity 0.1 & 96.4 & 0.200 & 0.934 &  \\
     & lr 0.001, proximity 0.3 & 97.3 & 0.102 & 0.717 &  \\
     & lr 0.001, proximity 1 & 98.0 & 0.055 & 0.556 &  \\
     & lr 0.001, proximity 3 & 96.2 & 0.029 & 0.422 &  \\
     & lr 0.01, proximity 0.1 & 99.5 & 0.046 & 0.602 &  \\
     & lr 0.01, proximity 0.3 & 99.3 & 0.039 & 0.555 &  \\
     & lr 0.01, proximity 1 & 98.9 & 0.027 & 0.437 &  \\
     & lr 0.01, proximity 3 & 97.9 & 0.024 & 0.362 & $\checkmark$ \\
    \bottomrule
\end{tabular}

\end{table}

Among the configurations, we select the one with lowest realism within 5 points of the best fidelity.
The grid covers the learning rate and the width of both flows, the weight $\beta$ of the classification loss for the state flow, the proximity penalty for both editors, and the learning rate of the OT editor, for a total of 28 configurations.
The closed-form renderers have no hyperparameters to search.

For every configuration in Table~\ref{tab:res_search}, we report fidelity, realism, and the shift $\lVert \hat{z}' - z \rVert$ (all standardized and divided by $\sqrt d$).
For the state flow, the classification loss plays a crucial role.
Without it, only 27\,\% of the target states are read in $\hat{z}'$, while $\beta = 0.1$ increases this share to 72\,\%.
A larger $\beta = 0.3$ achieves a slightly higher fidelity (77\,\%) but worse realism, so we select $\beta = 0.1$.
Further, both editors select the strongest proximity penalty in the grid.
Their fidelity depends little on the penalty, but a weaker penalty pushes the latents further and makes them less realistic.

\subsection{Additional Results} \label{subsec:res_latent_full}

In the following, we report the full results for each renderer across all combinations of training and test states.
Table~\ref{tab:res_latent_full} extends Tables~\ref{tab:res_true_target} and~\ref{tab:res_estimation} to every metric and every combination of training and test states.
We train every renderer with either the true states $s$ or the out-of-fold readings $\psi(z)$, and test it with four combinations of source and target states.

\begin{table*}[ht]
    \centering
    \footnotesize
    \setlength{\tabcolsep}{2.5pt}
    \caption{All metrics of every renderer for each combination of training states and test states (source, target) at $d = 768$. Columns as in Table~\ref{tab:res_true_target}; mean over five seeds.}
    \label{tab:res_latent_full}
    \resizebox{\linewidth}{!}{\begin{tabular}{@{}lllrrrrrrrrrrrrr@{}}
    \toprule
    & & & \multicolumn{4}{c}{Fidelity $\uparrow$} & \multicolumn{2}{c}{Preservation $\uparrow$} & \multicolumn{4}{c}{Realism} & \multicolumn{3}{c}{Downstream} \\
    \cmidrule(lr){4-7} \cmidrule(lr){8-9} \cmidrule(lr){10-13} \cmidrule(lr){14-16}
    Method & Train & Test (source, target) & Joint & $\texttt O$ & $\texttt D$ & $\texttt U$ & $\texttt T$ & $\texttt M$ & gap closed $\uparrow$ & shift & energy $\downarrow$ & std.\ shift & $\texttt Y'$ acc.\ $\uparrow$ & agree & Cram\'{e}r's $V$ \\
    \midrule
    Editor       & true $s$ & $s$, $s'$ & 98.4 & 99.7 & 99.9 & 100.0 & 98.8 & 72.1 & 0.126 & 0.429 & 0.002 & 0.325 & 66.1 & 66.3 & 0.053 \\
                 & true $s$ & $\psi(z)$, $s'$ & 98.4 & 99.7 & 99.9 & 100.0 & 98.8 & 72.1 & 0.126 & 0.429 & 0.002 & 0.325 & 66.1 & 66.3 & 0.053 \\
                 & true $s$ & $s$, $\omega_S(s)$ & 46.6 & 99.7 & 66.7 & 69.7 & 98.7 & 72.5 & 0.107 & 0.429 & 0.002 & 0.325 & 64.4 & 66.0 & 0.045 \\
                 & true $s$ & $\psi(z)$, $\omega_S(\psi(z))$ & 39.4 & 99.5 & 66.0 & 69.0 & 83.3 & 71.8 & 0.106 & 0.427 & 0.002 & 0.324 & 61.6 & 67.5 & 0.051 \\
                 & $\psi(z)$ & $s$, $s'$ & 96.0 & 99.1 & 99.9 & 100.0 & 97.0 & 71.2 & 0.128 & 0.429 & 0.002 & 0.325 & 65.2 & 67.1 & 0.064 \\
                 & $\psi(z)$ & $\psi(z)$, $s'$ & 96.0 & 99.1 & 99.9 & 100.0 & 97.0 & 71.2 & 0.128 & 0.429 & 0.002 & 0.325 & 65.2 & 67.1 & 0.064 \\
                 & $\psi(z)$ & $s$, $\omega_S(s)$ & 45.4 & 98.9 & 66.8 & 69.7 & 96.5 & 71.4 & 0.108 & 0.429 & 0.002 & 0.324 & 63.9 & 66.2 & 0.054 \\
                 & $\psi(z)$ & $\psi(z)$, $\omega_S(\psi(z))$ & 38.8 & 98.8 & 66.1 & 69.0 & 82.3 & 71.2 & 0.108 & 0.427 & 0.002 & 0.322 & 61.2 & 67.8 & 0.062 \\
    \midrule
    OT editor    & true $s$ & $s$, $s'$ & 96.7 & 99.2 & 99.8 & 100.0 & 97.6 & 65.7 & 0.149 & 0.499 & 0.003 & 0.379 & 65.0 & 63.7 & 0.052 \\
                 & true $s$ & $\psi(z)$, $s'$ & 96.6 & 99.2 & 99.8 & 100.0 & 97.6 & 65.7 & 0.149 & 0.499 & 0.003 & 0.379 & 65.0 & 63.7 & 0.052 \\
                 & true $s$ & $s$, $\omega_S(s)$ & 46.0 & 99.2 & 66.8 & 69.7 & 97.6 & 65.4 & 0.126 & 0.500 & 0.003 & 0.379 & 63.5 & 64.3 & 0.044 \\
                 & true $s$ & $\psi(z)$, $\omega_S(\psi(z))$ & 39.2 & 99.1 & 66.1 & 69.0 & 83.0 & 64.6 & 0.125 & 0.498 & 0.003 & 0.378 & 61.4 & 66.3 & 0.039 \\
                 & $\psi(z)$ & $s$, $s'$ & 95.1 & 98.9 & 99.9 & 100.0 & 96.3 & 65.2 & 0.154 & 0.503 & 0.003 & 0.382 & 64.6 & 64.4 & 0.041 \\
                 & $\psi(z)$ & $\psi(z)$, $s'$ & 95.1 & 98.9 & 99.9 & 100.0 & 96.3 & 65.2 & 0.154 & 0.503 & 0.003 & 0.382 & 64.6 & 64.4 & 0.041 \\
                 & $\psi(z)$ & $s$, $\omega_S(s)$ & 45.2 & 98.4 & 66.8 & 69.7 & 96.5 & 65.2 & 0.130 & 0.504 & 0.003 & 0.382 & 63.2 & 64.0 & 0.037 \\
                 & $\psi(z)$ & $\psi(z)$, $\omega_S(\psi(z))$ & 38.7 & 98.5 & 66.2 & 69.0 & 82.5 & 64.8 & 0.130 & 0.502 & 0.003 & 0.381 & 61.2 & 66.2 & 0.033 \\
    \midrule
    State flow   & true $s$ & $s$, $s'$ & 75.8 & 98.2 & 99.4 & 95.4 & 81.1 & 73.8 & 0.198 & 0.514 & 0.002 & 0.405 & 62.7 & 62.3 & 0.097 \\
                 & true $s$ & $\psi(z)$, $s'$ & 84.0 & 98.0 & 99.5 & 95.1 & 90.7 & 73.7 & 0.196 & 0.518 & 0.002 & 0.408 & 63.6 & 61.7 & 0.085 \\
                 & true $s$ & $s$, $\omega_S(s)$ & 38.0 & 98.0 & 66.7 & 69.3 & 80.9 & 73.5 & 0.177 & 0.514 & 0.002 & 0.404 & 62.0 & 62.4 & 0.095 \\
                 & true $s$ & $\psi(z)$, $\omega_S(\psi(z))$ & 37.2 & 98.0 & 66.2 & 68.8 & 79.6 & 73.4 & 0.177 & 0.515 & 0.002 & 0.404 & 61.3 & 62.3 & 0.099 \\
                 & $\psi(z)$ & $s$, $s'$ & 76.2 & 98.7 & 99.4 & 95.5 & 81.2 & 73.6 & 0.199 & 0.522 & 0.002 & 0.411 & 63.1 & 62.5 & 0.093 \\
                 & $\psi(z)$ & $\psi(z)$, $s'$ & 84.5 & 98.2 & 99.4 & 95.3 & 91.1 & 73.5 & 0.197 & 0.527 & 0.002 & 0.415 & 64.0 & 61.7 & 0.080 \\
                 & $\psi(z)$ & $s$, $\omega_S(s)$ & 38.2 & 98.5 & 66.7 & 69.1 & 81.1 & 73.3 & 0.178 & 0.523 & 0.002 & 0.411 & 62.1 & 62.9 & 0.085 \\
                 & $\psi(z)$ & $\psi(z)$, $\omega_S(\psi(z))$ & 37.4 & 98.6 & 66.2 & 68.8 & 79.6 & 73.3 & 0.177 & 0.523 & 0.002 & 0.411 & 61.7 & 62.8 & 0.090 \\
    \midrule
    OT flow      & true $s$ & $s$, $s'$ & 77.1 & 99.7 & 99.7 & 96.4 & 80.4 & 73.7 & 0.153 & 0.836 & 0.003 & 0.663 & 64.2 & 58.6 & 0.109 \\
                 & true $s$ & $\psi(z)$, $s'$ & 84.3 & 99.4 & 99.8 & 96.4 & 88.0 & 73.7 & 0.144 & 0.844 & 0.003 & 0.670 & 65.4 & 57.9 & 0.106 \\
                 & true $s$ & $s$, $\omega_S(s)$ & 38.4 & 99.6 & 66.8 & 69.0 & 80.6 & 73.7 & 0.129 & 0.835 & 0.003 & 0.661 & 62.5 & 58.7 & 0.109 \\
                 & true $s$ & $\psi(z)$, $\omega_S(\psi(z))$ & 37.5 & 99.5 & 66.2 & 68.8 & 78.7 & 73.9 & 0.128 & 0.836 & 0.003 & 0.662 & 62.1 & 58.7 & 0.116 \\
                 & $\psi(z)$ & $s$, $s'$ & 76.3 & 99.7 & 99.7 & 96.2 & 79.6 & 73.1 & 0.134 & 0.857 & 0.003 & 0.679 & 63.9 & 59.6 & 0.099 \\
                 & $\psi(z)$ & $\psi(z)$, $s'$ & 83.8 & 99.4 & 99.8 & 96.5 & 87.6 & 73.1 & 0.121 & 0.870 & 0.003 & 0.689 & 64.8 & 58.6 & 0.094 \\
                 & $\psi(z)$ & $s$, $\omega_S(s)$ & 37.7 & 99.7 & 66.7 & 68.7 & 79.8 & 73.0 & 0.112 & 0.854 & 0.003 & 0.676 & 62.0 & 60.0 & 0.099 \\
                 & $\psi(z)$ & $\psi(z)$, $\omega_S(\psi(z))$ & 36.9 & 99.5 & 66.2 & 68.4 & 78.1 & 73.1 & 0.112 & 0.854 & 0.003 & 0.676 & 61.7 & 59.6 & 0.104 \\
    \midrule
    State effect & true $s$ & $s$, $s'$ & 80.2 & 99.9 & 99.7 & 98.2 & 81.9 & 74.9 & 0.188 & 0.597 & 0.002 & 0.468 & 65.3 & 57.7 & 0.129 \\
                 & true $s$ & $\psi(z)$, $s'$ & 89.0 & 99.8 & 99.8 & 98.1 & 91.2 & 75.2 & 0.187 & 0.599 & 0.002 & 0.469 & 65.8 & 57.5 & 0.116 \\
                 & true $s$ & $s$, $\omega_S(s)$ & 39.1 & 100.0 & 66.7 & 69.5 & 81.4 & 74.8 & 0.163 & 0.597 & 0.002 & 0.467 & 62.1 & 58.5 & 0.118 \\
                 & true $s$ & $\psi(z)$, $\omega_S(\psi(z))$ & 38.2 & 99.8 & 66.2 & 68.9 & 79.5 & 74.9 & 0.162 & 0.597 & 0.002 & 0.467 & 61.4 & 58.4 & 0.120 \\
                 & $\psi(z)$ & $s$, $s'$ & 80.4 & 99.9 & 99.7 & 98.2 & 82.1 & 74.7 & 0.188 & 0.598 & 0.002 & 0.468 & 64.9 & 58.2 & 0.125 \\
                 & $\psi(z)$ & $\psi(z)$, $s'$ & 89.5 & 99.8 & 99.7 & 98.1 & 91.7 & 75.0 & 0.186 & 0.600 & 0.002 & 0.470 & 65.8 & 57.8 & 0.111 \\
                 & $\psi(z)$ & $s$, $\omega_S(s)$ & 39.3 & 100.0 & 66.7 & 69.6 & 81.9 & 74.7 & 0.163 & 0.598 & 0.002 & 0.468 & 62.3 & 58.8 & 0.115 \\
                 & $\psi(z)$ & $\psi(z)$, $\omega_S(\psi(z))$ & 38.5 & 99.8 & 66.2 & 69.0 & 80.2 & 74.9 & 0.162 & 0.598 & 0.002 & 0.467 & 61.6 & 58.9 & 0.116 \\
    \midrule
    Group OT     & true $s$ & $s$, $s'$ & 26.8 & 99.9 & 55.0 & 57.1 & 76.1 & 71.2 & 0.161 & 0.801 & 0.002 & 0.636 & 61.3 & 62.9 & 0.084 \\
                 & true $s$ & $\psi(z)$, $s'$ & 26.7 & 99.8 & 55.0 & 57.1 & 76.1 & 71.2 & 0.160 & 0.800 & 0.002 & 0.635 & 61.1 & 62.9 & 0.081 \\
                 & true $s$ & $s$, $\omega_S(s)$ & 26.8 & 99.9 & 55.0 & 57.1 & 76.1 & 71.2 & 0.161 & 0.801 & 0.002 & 0.636 & 61.3 & 62.9 & 0.084 \\
                 & true $s$ & $\psi(z)$, $\omega_S(\psi(z))$ & 26.7 & 99.8 & 55.0 & 57.1 & 76.1 & 71.2 & 0.160 & 0.800 & 0.002 & 0.635 & 61.1 & 62.9 & 0.081 \\
                 & $\psi(z)$ & $s$, $s'$ & 27.0 & 99.8 & 55.0 & 57.3 & 75.9 & 71.6 & 0.160 & 0.802 & 0.002 & 0.637 & 61.6 & 62.6 & 0.089 \\
                 & $\psi(z)$ & $\psi(z)$, $s'$ & 26.8 & 99.7 & 55.0 & 57.2 & 75.9 & 71.6 & 0.160 & 0.801 & 0.002 & 0.636 & 61.4 & 62.6 & 0.086 \\
                 & $\psi(z)$ & $s$, $\omega_S(s)$ & 27.0 & 99.8 & 55.0 & 57.3 & 75.9 & 71.6 & 0.160 & 0.802 & 0.002 & 0.637 & 61.6 & 62.6 & 0.089 \\
                 & $\psi(z)$ & $\psi(z)$, $\omega_S(\psi(z))$ & 26.8 & 99.7 & 55.0 & 57.2 & 75.9 & 71.6 & 0.160 & 0.801 & 0.002 & 0.636 & 61.4 & 62.6 & 0.086 \\
    \midrule
    Identity $\hat{z}' = z$ & -- & $s$, $\omega_S(s)$ & 0.1 & 0.3 & 56.5 & 51.1 & 81.0 & 74.0 & 0.000 & 0.000 & 0.002 & 0.000 & 49.4 & 100.0 & 0.335 \\
    Constant direction & -- & $s$, $\omega_S(s)$ & 13.0 & 48.5 & 56.1 & 50.5 & 81.1 & 74.3 & 0.097 & 0.343 & 0.002 & 0.267 & 55.5 & 76.3 & 0.237 \\
    Real $\varphi(x')$ & -- & -- & 81.9 & 98.9 & 100.0 & 99.3 & 83.4 & 74.3 & 1 & 1 & 0 & -- & 64.8 & 56.9 & 0.116 \\
    \bottomrule
\end{tabular}
}
\end{table*}

The combination $(s, s')$ uses the true source and the true counterfactual state, which corresponds to the renderer in Table~\ref{tab:res_true_target}.
The combination $(\psi(z), s')$ replaces the true source state with the reading of $\psi$, and $(s, \omega_S(s))$ applies the operator to the true source state.
Finally, $(\psi(z), \omega_S(\psi(z)))$ corresponds to the deployment setting used in practice when true states are not available.
In addition to the columns of Table~\ref{tab:res_true_target}, we report the energy distance between the sets $\{\hat{z}'\}$ and $\{\varphi(x')\}$ and the shift $\lVert \hat{z}' - z \rVert$, both standardized and divided by $\sqrt d$.
Furthermore, we report Cram\'{e}r's $V$ between the factual region and the predicted class as done in Table~\ref{tab:res_fairness}.
Unlike there, where every unit is moved to Western Europe, each unit is moved here to its own target region $k$, under which its counterfactual CV $x'$ was generated.

\section{Decoder} \label{app:decoder}

We also examine how well the latent counterfactuals $\hat{z}'$ can be decoded into text. 
This allows us to evaluate our method from a different perspective, extending our analysis in Sections~\ref{sec:res_renderer} and~\ref{sec:res_mlo}.
While the evaluation reader $\psi_{\mathrm{eval}}$ only tells us on which side of its decision boundaries the predicted $\hat{z}'$ lies, a decoded CV shows which facts the latent actually carries over into the text.

To convert a latent $\hat{z}'$ into text, we implement a text decoder $\varphi^{-1}: \mathcal Z \rightarrow \mathcal X$ which can be seen as a learned approximate inverse of the frozen encoder $\varphi$. 
For our experiments, we choose a pre-trained decoder model and opt for the Gemma 3 language decoder, since its encoder family showed the best performance in the preceding experiments. 
We test two variants of Gemma 3, one with 270M and one with 1B parameters. 
Since neither variant reads our latent vectors out of the box, we train a two-layer MLP with a hidden width of 768 and the GELU activation function that maps the latent vector to 16 prefix embeddings corresponding to the input space of the language model. 
Then, we adapt the language model using LoRA~\citep{hu2022lora}.
LoRA learns a low-dimensional update of the full model while its base weights stay frozen.
As a result, the fine-tuning amounts to about 4\% (270M) and 2\% (1B) of each layer's weights.
We train the MLP and LoRA updates jointly on the factual CV $x$ from the encodings $\varphi(x)$. 
We use 2,800 of the 3,000 observations as training units and the remaining 200 to select the epoch with the lowest per-token loss. 
We separately train one decoder for each latent width $d \in \{256, 768\}$ and model size pair.

\begin{table}[h] 
  \centering
  \footnotesize
  \setlength{\tabcolsep}{4pt}
  \caption{Upper panel: Decoded CVs from true encodings $\varphi(x')$ against the true counterfactual CV $x'$ on the $n=1,000$ test units. Fidelity: accuracy (\%) of the facts, extracted from the text via regular expressions, over the units whose $x'$ states them unambiguously (joint: $n = 970$, $\texttt O$: $n = 988$, $\texttt D$: $n = 982$, $\texttt U$: $n = 1{,}000$). Lower panel: Decoded CVs from the predicted counterfactual latent $\hat{z}'$, produced by the pipeline with the state flow as renderer.}
  \label{tab:decoder}
\begin{tabular}{@{}rllrrrrrrrr@{}}
  \toprule
  & & & \multicolumn{4}{c}{{\bfseries\boldmath Fidelity $\uparrow$}} \\
  \cmidrule(lr){4-7}
  {\bfseries\boldmath $d_Z$} & {\bfseries\boldmath Decoder} & {\bfseries\boldmath Size} & {\bfseries\boldmath Joint} & {\bfseries\boldmath $\texttt O$} & {\bfseries\boldmath $\texttt D$} & {\bfseries\boldmath $\texttt U$} & {\bfseries\boldmath Char. sim. $\uparrow$} & {\bfseries\boldmath chrF $\uparrow$} & {\bfseries\boldmath ROUGE-L $\uparrow$} & {\bfseries\boldmath BERTScore $F_1\uparrow$} \\
  \midrule
  \multicolumn{11}{l}{\textit{$\varphi^{-1}(\varphi(x'))$ against $x'$}} \\
  256 & Gemma 3 & 270M & 68.4 & 93.7 & 94.7 & 77.4 & 0.321 & 0.555 & 0.289 & 0.8895 \\
  256 & Gemma 3 & 1B & 32.0 & 97.3 & 54.9 & 56.5 & 0.308 & 0.547 & 0.272 & 0.8872 \\
  256 & Retrieval & -- & 36.5 & 97.6 & 68.4 & 52.9 & 0.312 & 0.565 & 0.280 & 0.8903 \\
  768 & Gemma 3 & 270M & 58.7 & 95.6 & 94.9 & 64.3 & 0.319 & 0.555 & 0.288 & 0.8898 \\
  768 & Gemma 3 & 1B & 55.2 & 98.4 & 89.3 & 62.9 & 0.310 & 0.553 & 0.278 & 0.8882 \\
  768 & Retrieval & -- & 35.9 & 97.8 & 68.2 & 52.3 & 0.313 & 0.565 & 0.282 & 0.8904 \\
  \midrule
  \multicolumn{11}{l}{\textit{$\varphi^{-1}(\hat{z}')$ against $x'$}} \\
  256 & Gemma 3 & 270M & 29.8 & 73.6 & 64.7 & 63.0 & 0.313 & 0.547 & 0.277 & 0.8878 \\
  256 & Gemma 3 & 1B & 25.8 & 83.3 & 51.3 & 55.3 & 0.307 & 0.545 & 0.270 & 0.8868 \\
  256 & Retrieval & -- & 20.6 & 64.1 & 57.1 & 47.9 & 0.315 & 0.566 & 0.284 & 0.8910 \\
  768 & Gemma 3 & 270M & 25.5 & 64.3 & 65.3 & 59.4 & 0.312 & 0.548 & 0.280 & 0.8883 \\
  768 & Gemma 3 & 1B & 28.2 & 72.5 & 62.3 & 59.3 & 0.308 & 0.549 & 0.274 & 0.8875 \\
  768 & Retrieval & -- & 16.3 & 48.0 & 57.6 & 46.8 & 0.318 & 0.568 & 0.290 & 0.8918 \\
  \midrule
  -- & Unedited $x$ & -- & 0.0 & 0.0 & 55.9 & 52.1 & 0.443 & 0.676 & 0.467 & 0.9225 \\
  \bottomrule
\end{tabular}

\end{table}

For evaluation, we compare each decoded CV, $\varphi^{-1}(\hat{z}')$, with the counterfactual CV $x'$ generated by our adapted LIBERTy~\cite{toker_liberty_2026} approach on the 1,000 test observations. 
We extract the state facts from both CVs using keyword matching with regular expressions, where we read off $\texttt O$ as the region of the named country, $\texttt D$ as the degree, and $\texttt U$ as the ranking tier of the university. 
Since both $\texttt T$ and $\texttt M$ appear in the CV only via implicit phrasings, we cannot identify them via this rule-based extraction and thus exclude them from evaluation. 
We then report the accuracy of the facts in each generated CV, both separately for each feature and jointly across all three. 
Separately, we assess the text similarity between $\varphi^{-1}(\hat{z}')$ and $x'$ with three lexical and one embedding-based metric.
\emph{Character similarity} measures the number of inserted, deleted, and substituted characters that turn one text into the other \citep{levenshtein1966binary}.
\emph{chrF} corresponds to the F-score of the character $n$-grams ($n \le 6$) between both texts \citep{popovic2015chrf}.
\emph{ROUGE-L} depicts the F1 score of the longest common subsequence of words between both texts \citep{lin2004rouge}.
Moreover, \emph{BERTScore} matches every token of one text with its most similar token of the other by the cosine similarity of their contextual RoBERTa-large embeddings and reports the F1 score of these matches \citep{zhang2020bertscore}. 
Contrary to the three lexical metrics, it accounts for paraphrases.
As additional baselines, we construct \emph{retrieval}, which, instead of generating a CV, returns the training CV whose latent is most similar to the decoded latent in terms of cosine similarity, and \emph{unedited}, which takes the factual CV $x$ as is and thus scores the result of doing nothing.

\begin{table}[h]
  \centering
  \footnotesize
  \setlength{\tabcolsep}{2pt}
  \caption{Decoded $\hat{z}'$ of all six renderers against the true counterfactual CV $x'$ using the Gemma 3 270M decoder on the 768-dimensional latents with $n=1,000$ test units. Each renderer $\rho$ is trained on and fed with $\psi(z)$ as source state and tested with either the true counterfactual state $s'$ or the operator's draw $\omega_S(\psi(z))$ as target state. The group OT only conditions on $\texttt O$. Facts are extracted using regular expressions and scored against $x$, over the units whose $x$ states them unambiguously (joint: $n = 972$, $\texttt O$: $n = 989$, $\texttt D$: $n = 983$, $\texttt U$: $n = 1{,}000$). Additional baselines: $\varphi^{-1}(\varphi(x'))$ decodes the latent of the true counterfactual CV, which would correspond to a perfect edit. $\varphi^{-1}(\varphi(x))$ decodes the latent of the unedited factual CV, and we separately score it against $x'$ and $x$.}
  \label{tab:decoder_renderers}
  \resizebox{\linewidth}{!}{
\begin{tabular}{@{}lcccccccccccccccc@{}}
  \toprule
  & \multicolumn{2}{c}{{\bfseries\boldmath $\texttt O$}} & \multicolumn{2}{c}{{\bfseries\boldmath $\texttt D$}} & \multicolumn{2}{c}{{\bfseries\boldmath $\texttt U$}} & \multicolumn{2}{c}{{\bfseries\boldmath Joint}} & \multicolumn{2}{c}{{\bfseries\boldmath Char. sim. $\uparrow$}} & \multicolumn{2}{c}{{\bfseries\boldmath chrF $\uparrow$}} & \multicolumn{2}{c}{{\bfseries\boldmath ROUGE-L $\uparrow$}} & \multicolumn{2}{c}{{\bfseries\boldmath BERTScore $F_1\uparrow$}} \\
  \cmidrule(lr){2-3}\cmidrule(lr){4-5}\cmidrule(lr){6-7}\cmidrule(lr){8-9}\cmidrule(lr){10-11}\cmidrule(lr){12-13}\cmidrule(lr){14-15}\cmidrule(lr){16-17}
  {\bfseries\boldmath Test} & {\bfseries\boldmath $s'$} & {\bfseries\boldmath $\omega_S(\psi(z))$} & {\bfseries\boldmath $s'$} & {\bfseries\boldmath $\omega_S(\psi(z))$} & {\bfseries\boldmath $s'$} & {\bfseries\boldmath $\omega_S(\psi(z))$} & {\bfseries\boldmath $s'$} & {\bfseries\boldmath $\omega_S(\psi(z))$} & {\bfseries\boldmath $s'$} & {\bfseries\boldmath $\omega_S(\psi(z))$} & {\bfseries\boldmath $s'$} & {\bfseries\boldmath $\omega_S(\psi(z))$} & {\bfseries\boldmath $s'$} & {\bfseries\boldmath $\omega_S(\psi(z))$} & {\bfseries\boldmath $s'$} & {\bfseries\boldmath $\omega_S(\psi(z))$} \\
  \midrule
  \multicolumn{17}{@{}l}{\textit{$\varphi^{-1}(\hat{z}')$ against $x'$}} \\
  \multicolumn{17}{@{}l}{\emph{Minimal edit}} \\
  Editor & 35.3 & 34.3 & 90.9 & 64.6 & 66.4 & 58.9 & 20.7 & 13.5 & 0.313 & 0.313 & 0.551 & 0.550 & 0.282 & 0.282 & 0.8886 & 0.8885 \\
  OT editor & 35.4 & 34.8 & 92.9 & 65.8 & 70.2 & 60.7 & 23.7 & 13.9 & 0.311 & 0.311 & 0.550 & 0.548 & 0.280 & 0.278 & 0.8883 & 0.8880 \\
  \multicolumn{17}{@{}l}{\emph{Constant-noise edit}} \\
  State flow & 63.2 & 64.3 & 93.0 & 65.3 & 64.1 & 59.4 & 37.4 & 25.5 & 0.313 & 0.312 & 0.551 & 0.548 & 0.282 & 0.280 & 0.8888 & 0.8883 \\
  OT flow & 92.1 & 91.6 & 95.4 & 66.2 & 67.7 & 59.9 & 59.4 & 38.6 & 0.306 & 0.307 & 0.539 & 0.540 & 0.271 & 0.273 & 0.8854 & 0.8858 \\
  \multicolumn{17}{@{}l}{\emph{Closed form}} \\
  State effect & 75.0 & 76.2 & 95.5 & 66.1 & 66.0 & 60.4 & 46.6 & 31.4 & 0.313 & 0.311 & 0.550 & 0.549 & 0.282 & 0.280 & 0.8886 & 0.8881 \\
  Group OT & 92.5 & 92.5 & 56.8 & 56.8 & 57.7 & 57.7 & 31.3 & 31.3 & 0.311 & 0.311 & 0.548 & 0.548 & 0.279 & 0.279 & 0.8880 & 0.8880 \\
  \midrule
  $\varphi^{-1}(\varphi(x'))$ against $x'$ & \multicolumn{2}{c}{95.6} & \multicolumn{2}{c}{94.9} & \multicolumn{2}{c}{64.3} & \multicolumn{2}{c}{58.7} & \multicolumn{2}{c}{0.319} & \multicolumn{2}{c}{0.555} & \multicolumn{2}{c}{0.288} & \multicolumn{2}{c}{0.8898} \\
  $\varphi^{-1}(\varphi(x))$ against $x'$ & \multicolumn{2}{c}{1.0} & \multicolumn{2}{c}{54.1} & \multicolumn{2}{c}{43.9} & \multicolumn{2}{c}{0.3} & \multicolumn{2}{c}{0.311} & \multicolumn{2}{c}{0.547} & \multicolumn{2}{c}{0.278} & \multicolumn{2}{c}{0.8878} \\
  $\varphi^{-1}(\varphi(x))$ against $x$ & \multicolumn{2}{c}{95.6} & \multicolumn{2}{c}{95.2} & \multicolumn{2}{c}{65.6} & \multicolumn{2}{c}{60.5} & \multicolumn{2}{c}{0.316} & \multicolumn{2}{c}{0.556} & \multicolumn{2}{c}{0.287} & \multicolumn{2}{c}{0.8894} \\
  \bottomrule
\end{tabular}
}
\end{table}

We examine the effect of the decoder's model size as well as the latent embedding dimension in Table~\ref{tab:decoder}.
In the upper panel, we evaluate the decoder's performance by encoding and decoding the true counterfactual CV text, $\varphi^{-1}(\varphi(x'))$.
By doing so, we eliminate the estimation uncertainty of $\hat{z}'$, induced through our pipeline by fitting the reader and the renderer, and isolate the variation of the decoder itself. 
We first take a look at the decoder for the 768-dimensional latent vectors, which permits comparison to the main experiments in Section~\ref{sec:res_renderer}.
The Gemma 3 270M decoder mentions the region and the degree of $x'$ in about 95\,\% of the CVs, the university tier in 64\,\%, and all three jointly in about 59\,\% of all cases. 
At first glance, this seems to stand in contrast to the results from Table~\ref{tab:res_reader}, where $\psi$ reads $\texttt U$ from the factual latents at 99\,\% accuracy. 
The contrast suggests, however, that the necessary information about $\texttt U$ is indeed present in the latent, but the decoder does not verbalize it reliably.
The 256-dimensional 270M decoder does so better (77\,\%) but loses a small amount of information about $\texttt O$ (94\,\%). 
In terms of decoder size, 1B decoders are not generally better than 270M decoders.
Concerning \emph{retrieval}, matching the training CV with the nearest latent slightly improves region accuracy while losing much of the information about degree and university tier.
Moving on to the text similarity metrics, they hardly differ among the decoders. 
Comparing BERTScore across all versions, the value changes only minimally, from 0.887 to 0.892, which is, however, notably below the BERTScore of the unedited CV $x$, 0.923. 
This shows that the decoder paraphrases the CV, and hence its wording differs from the exact wording of $x'$. 
Further, this rephrasing is more substantial than merely changing the state information, since the factual $x$ is closer to $x'$ in BERTScore than any of the decoded CVs. 

Looking at the lower panel of Table~\ref{tab:decoder}, we evaluate the decoder on the predicted counterfactual latent $\hat{z}'$ which is produced by the full pipeline with the state flow as renderer.
The text similarity stays close to the upper panel, but the accuracy of all facts is lower, which is expected since $\hat{z}'$ carries the estimation error of the pipeline.

To further isolate the source of variation induced by the pipeline, we construct Table~\ref{tab:decoder_renderers}, which reports the decoded edits of all six renderers.
We implement each renderer once with the true counterfactual state $s'$ and once with the operator's draw $\omega_S(\psi(z))$ as the target state at test time, and score their decoded CVs against $x'$.
Across all renderers except the group OT, the degree's accuracy falls from 91--96\,\% when conditioning on $s'$ to 65--66\,\% when using $\omega_S(\psi(z))$. The university tier drops from 64--70\,\% to 59--61\,\% accordingly. 
This drop highlights the error introduced by the operator and isolates it from the renderers' estimation uncertainty. 
Aligning with our findings from Section~\ref{sec:res_mlo}, the operator itself reaches the true $\texttt D$ in only about 67\,\% of all cases and the true $\texttt U$ in only 70\,\%. 
Hence, a renderer that realizes the operator's suggested target cannot be more accurate than the operator itself. 
Furthermore, when measuring text similarity across all renderers, the BERTScore ranges from 0.885 to 0.889, which is very close to the BERTScore of 0.890 for comparing the decoded CV with the true counterfactual latent.
This implies that a) the renderers change the facts without degrading the decoded text quality, and b) the decoder's paraphrase dominates the wording.
We illustrate one such decoded counterfactual CV in Figure~\ref{fig:decoder_example}.

\begin{table}
  \centering
  \footnotesize
  \setlength{\tabcolsep}{3pt}
  \caption{Facts extracted from the decoded $\hat{z}'$ obtained from various renderers using regular expressions. For each fact, we only use the units where the true counterfactual state $s'$ is different from the factual state $s$, i.e., $s'\neq s$ ($\texttt O$: $n = 1{,}000$, $\texttt D$: $n = 433$, $\texttt U$: $n = 479$). We report the shares (\%) of decoded CVs that correctly state the new value of $s'$ (realized), still report the value of $s$ (kept), or provide a different or no value (other). Joint depicts the fraction where the decoded CV states all three facts of $s'$ (realized) or of $s$ (kept), with $n = 1{,}000$ since $s'$ always changes $\texttt O$. The additional baselines correspond to those in Table~\ref{tab:decoder_renderers}.}
  \label{tab:decoder_commands}
  \resizebox{\linewidth}{!}{
\begin{tabular}{@{}lrrrrrrrrrrrr@{}}
  \toprule
  & \multicolumn{3}{c}{{\bfseries\boldmath $\texttt O$}} & \multicolumn{3}{c}{{\bfseries\boldmath $\texttt D$}} & \multicolumn{3}{c}{{\bfseries\boldmath $\texttt U$}} & \multicolumn{3}{c}{{\bfseries\boldmath Joint}} \\
  \cmidrule(lr){2-4}\cmidrule(lr){5-7}\cmidrule(lr){8-10}\cmidrule(lr){11-13}
  {\bfseries\boldmath Renderer} & {\bfseries\boldmath Realized $\uparrow$} & {\bfseries\boldmath Kept $\downarrow$} & {\bfseries\boldmath Other} & {\bfseries\boldmath Realized $\uparrow$} & {\bfseries\boldmath Kept $\downarrow$} & {\bfseries\boldmath Other} & {\bfseries\boldmath Realized $\uparrow$} & {\bfseries\boldmath Kept $\downarrow$} & {\bfseries\boldmath Other} & {\bfseries\boldmath Realized $\uparrow$} & {\bfseries\boldmath Kept $\downarrow$} & {\bfseries\boldmath Other} \\
  \midrule
  \multicolumn{13}{@{}l}{\emph{Minimal edit}} \\
  Editor & 35.5 & 56.0 & 8.5 & 86.4 & 8.8 & 4.8 & 59.9 & 31.1 & 9.0 & 21.0 & 18.2 & 60.8 \\
  OT editor & 35.6 & 54.2 & 10.2 & 88.7 & 8.3 & 3.0 & 62.4 & 30.1 & 7.5 & 24.2 & 19.0 & 56.8 \\
  \multicolumn{13}{@{}l}{\emph{Constant-noise edit}} \\
  State flow & 63.5 & 23.8 & 12.7 & 89.8 & 6.5 & 3.7 & 62.0 & 26.5 & 11.5 & 38.2 & 9.2 & 52.6 \\
  OT flow & 92.2 & 1.8 & 6.0 & 96.1 & 1.6 & 2.3 & 68.9 & 20.9 & 10.2 & 59.7 & 0.6 & 39.7 \\
  \multicolumn{13}{@{}l}{\emph{Closed form}} \\
  State effect & 75.1 & 13.6 & 11.3 & 96.1 & 1.4 & 2.5 & 66.8 & 21.1 & 12.1 & 47.1 & 4.5 & 48.4 \\
  Group OT & 92.5 & 0.8 & 6.7 & 16.6 & 72.1 & 11.3 & 48.6 & 37.8 & 13.6 & 31.6 & 0.0 & 68.4 \\
  \midrule
  $\varphi^{-1}(\varphi(x'))$ & 94.8 & 0.8 & 4.4 & 94.7 & 1.4 & 3.9 & 66.0 & 22.1 & 11.9 & 58.3 & 0.2 & 41.5 \\
  $\varphi^{-1}(\varphi(x))$ (no edit) & 1.0 & 95.1 & 3.9 & 1.2 & 96.1 & 2.8 & 22.3 & 67.6 & 10.0 & 0.3 & 60.4 & 39.3 \\
  \bottomrule
\end{tabular}
}
\end{table}

To examine the remaining error that can be attributed to the decoder, we again implement the renderers using the true state $s'$, and record the readings of the decoded CVs in Table~\ref{tab:decoder_commands}. 
Here, for each fact, we ask what the decoder realized in the CV when the state was moved from $s$ to new $s'$. 
So for each fact, we take the subsample of CVs from the test set where $s'$ changes the fact, and report the share of decoded CVs that state the new value correctly (\emph{realized}), still the value of the factual CV $x$ (\emph{kept}), or another or no value (\emph{other}). 

Table~\ref{tab:decoder_commands} illustrates that the renderers differ most in the region of origin. The OT flow and the group OT name a country of the correct target region in 92\,\% of the CVs, which is close to the decoder's upper bound of 96\,\% that can be read off Table~\ref{tab:decoder_renderers} ($\varphi^{-1}(\varphi(x'))$ against $x'$).
In contrast, the decoded minimal edits state the target region in only 35\,\% of all cases, although $\psi_{\mathrm{eval}}$ identifies the target region in at least 98.7\,\% as we have reported in Table~\ref{tab:res_true_target}. 
Instead, minimal edits keep the region of the factual CV $x$ in 54--56\,\% of the CVs and map to \emph{other} in only 8--10\,\%.
Hence, the failures of minimal edits stem from the fact that their changes to the latent space are so small that they move the latent space across the reader's decision boundary but leave the decoded CV largely unchanged.
This aligns with our findings from Table~\ref{tab:res_true_target}, where minimal edits write $\texttt T$ more clearly than real texts do, implying a preference to target the reader's decision boundaries rather than moving towards the counterfactual.
In contrast, the OT flow accounts for the largest share of all state changes, achieving a joint realization of roughly 60\,\%.
This is basically as accurate as the decoding of the true counterfactual latents $\varphi^{-1}(\varphi(x'))$. 
Hence, OT flow edits carry everything about $\texttt O$, $\texttt D$ and $\texttt U$ that the decoder can express in text.

Comparing the performance across all renderers in Table~\ref{tab:decoder_commands}, the best renderer realizes the new university tier in only 69\,\% at most (OT flow).
Similarly, decoding the real latent $\varphi(x')$ realizes the new university tier in only 66\,\%.
Both findings imply that the decoding of the university tier is limited by the decoder itself rather than by the renderers' edits.
This is intuitive when considering that the university tier is only mentioned in the CVs in a few words, e.g.\ ``global top 100'' or ``global top 500'', which differ in a single number.
Further, since we use a rule-based approach to extract facts from the CVs, our evaluation is limited by how well the rules capture the intended meaning of those facts.

\newsavebox{\exampledecoded}
\begin{figure}[p]
  \centering
  \boxcaptions
  \renewcommand{\changed}[1]{\highlighted{blue!70!black}{blue!12}{#1}}
  \sbox{\exampledecoded}{\begin{minipage}{\linewidth}
  \begin{tcbraster}[raster columns=3, raster equal height, raster column skip=6pt, raster after skip=0pt]
  \begin{tcolorbox}[simbox, unbreakable, title={(a)~\boxicon{cv}Counterfactual CV $x'$}]
  \input{generated/simulation/example_cv_counterfactual}
  \end{tcolorbox}
  \begin{tcolorbox}[simbox, unbreakable, title={(b)~\boxicon{cv}$\varphi^{-1}(\varphi(x'))$}]
  \input{generated/decoder/example_oracle}
  \end{tcolorbox}
  \begin{tcolorbox}[simbox, unbreakable, title={(c)~\boxicon{cv}$\varphi^{-1}(\hat{z}')$}]
  \input{generated/decoder/example_predicted}
  \end{tcolorbox}
  \end{tcbraster}
  \end{minipage}}%
  \ifdim\dimexpr\ht\exampledecoded+\dp\exampledecoded\relax>0.88\textheight
    \resizebox*{!}{0.88\textheight}{\usebox{\exampledecoded}}%
  \else
    \usebox{\exampledecoded}%
  \fi
  \caption{Decoded CVs of unit $i = \exUnit$ under $do(\texttt O = \text{\exTarget})$, the worked example of Figure~\ref{fig:example_worlds}. (a) The true counterfactual CV $x'$, with the facts changed by the intervention in \changed{blue}. (b) The text decoded from the latent $\varphi(x')$ of the true counterfactual CV and (c) from the output $\hat{z}'$ of the latent operation, both by the Gemma 3 270M decoder on the 768-dimensional latents of the main experiment, so $\hat{z}'$ is the edit of the state flow in Table~\ref{tab:res_latent_full}. The facts of $\texttt O$, $\texttt D$ and $\texttt U$ (Table~\ref{tab:decoder_renderers}) are marked \factright{green} if they match $x'$ and \factwrong{red} if not; the country counts as matching if it lies in the region of $x'$, the value of $\texttt O$.}
  \label{fig:decoder_example}
  \Description{Three framed text boxes side by side, each a CV of about 330 words for a police officer applicant. Left: the true counterfactual CV, in which Spain, a Master's degree, and a university in the global top 100 are highlighted in blue. Middle: the CV decoded from the latent of the true counterfactual CV, which names a Master's degree in green and Mexico and a university in the global top 500 in red. Right: the CV decoded from the edited latent, which names Spain and a Master's degree in green and a university in the global top 500 in red.}
\end{figure}

\section{Compute and Wall-Clock Time} \label{app:compute}

We report the hardware and the approximate wall-clock time of the runs behind the results of this paper.
All times are rounded. We exclude development runs, failed attempts, and the LLM-based generation of the simulated texts.

\paragraph{Encoder}
All encodings and readers trained for the encoder comparison in Appendix~\ref{app:encoder} ran on a machine with an Intel Core i7-7700 (3.60\,GHz, four cores and eight threads) and 63\,GiB of RAM, using four threads and one job at a time.
The encoding took around 36 minutes for EmbeddingGemma-300m, 35 minutes for Nomic Embed v1.5, 2.2 hours for Qwen3-Embedding-0.6B and 24 minutes for LangVAE.
Fitting the 510 readers, $\psi$ and $\psi_{\mathrm{eval}}$, for the encoder comparison took about 1.3 hours.

\paragraph{Renderers}
The main experiment from Section~\ref{sec:results} and Appendix~\ref{app:results_mlo} ran on a machine with an Apple M2 Pro (six performance and four efficiency cores) and 16\,GiB of RAM, using the default of six PyTorch threads, with all models fitted one after another.
Fitting the readers $\psi$ and $\psi_{\mathrm{eval}}$ and the downstream predictor $\pi$, together with the grid search of Table~\ref{tab:res_search}, took about 45 minutes.
Fitting all 60 renderers reported in this paper took about 1.2 hours, and evaluating them about 45 minutes.

\paragraph{Decoder}
The decoder experiments reported in Appendix~\ref{app:decoder} ran on a machine with two Intel Xeon Gold 6226R CPUs (32 cores in total), 125\,GiB of RAM and four NVIDIA GeForce RTX 2080 Ti GPUs with 11\,GiB of memory each, in 32-bit floating point.
Training the four decoders in parallel, one per GPU, took about 16 hours, and decoding the 19,000 CVs of Tables~\ref{tab:decoder} and~\ref{tab:decoder_renderers} on all four GPUs took about 21.5 hours, totaling about 111 GPU hours.

\end{document}